\documentclass[letterpaper]{article} % DO NOT CHANGE THIS
\usepackage{aaai2027}  % DO NOT CHANGE THIS
\usepackage[hyphens]{url}  % DO NOT CHANGE THIS
\usepackage{graphicx} % DO NOT CHANGE THIS
\usepackage{natbib}  % DO NOT CHANGE THIS AND DO NOT ADD ANY OPTIONS TO IT
\usepackage{caption} % DO NOT CHANGE THIS AND DO NOT ADD ANY OPTIONS TO IT
\usepackage{algorithm}
\usepackage{algorithmic}

\usepackage{newfloat}
\usepackage{listings}
\DeclareCaptionStyle{ruled}{labelfont=normalfont,labelsep=colon,strut=off} % DO NOT CHANGE THIS
\floatstyle{ruled}
\newfloat{listing}{tb}{lst}{}
\floatname{listing}{Listing}

\usepackage{booktabs}
\usepackage{amsmath}
\usepackage{amssymb}
\usepackage{amsfonts}
\usepackage[utf8]{inputenc}
\usepackage{multirow}
\usepackage{hhline}
\usepackage{enumitem}

\title{Enhancing Structural Fitness Evaluation Fidelity in LLM-driven Automated Heuristic Design via Affordable Parameter Optimization}
\author{
    Qinglong Hu\textsuperscript{\rm 1}, Xialiang Tong\textsuperscript{\rm 2}, Mingxuan Yuan\textsuperscript{\rm 2}, Qingfu Zhang\textsuperscript{\rm 1}
}
\affiliations{
    \textsuperscript{\rm 1}Department of Computer Science, City University of Hong Kong\\
    \textsuperscript{\rm 2}Huawei Noah’s Ark Lab\\
    qinglhu2-c@my.cityu.edu.hk, qingfu.zhang@cityu.edu.hk
}

\begin{document}

\maketitle

\begin{abstract}
Existing Large Language Model-driven Heuristic Design (LHD) frameworks typically evaluate generated heuristics using the default parameters embedded within the generated code. We identify a key flaw in this evaluation practice: unoptimized parameters distort the structural fitness evaluation of candidate heuristics, triggering rank inversions that misdirect the search process. While integrating in-the-loop parameter optimization (PO) effectively mitigates this evaluation distortion, it creates prohibitive computational overhead due to the extensive evaluations required. To address this efficiency-effectiveness dilemma, we propose \textbf{O}nline \textbf{I}nstance \textbf{S}pace \textbf{A}nalysis (OISA), a framework-agnostic and feature-free plugin that makes in-the-loop PO computationally affordable. By analyzing the evaluation data accumulated during the LHD process, OISA continuously characterizes the instance space and dynamically distills the full set of instances into a representative coreset, thereby reducing evaluation costs while preserving structural evaluation fidelity. Experiments across three representative LHD methods spanning three tasks show that OISA consistently maintains final heuristic performance while reducing evaluation costs by up to 45.6\%, enabling high-fidelity heuristic design at lower computational cost.
\end{abstract}

\begin{links}
    \link{Code}{https://github.com/QingL2000/OISA}
\end{links}

\section{Introduction}
Large Language Model (LLM)-driven Heuristic Design (LHD) has recently emerged as a promising paradigm~\citep{26Ma}. By coupling LLMs with automated search loops (e.g., evolutionary computation, tree search, or beam search), LHD eliminates intensive human expert effort and has found successful applications across diverse domains~\citep{romera2024mathematical, van2024llamea, shojaee2025llmsr}. Crucial to the LHD loop is fitness evaluation, which provides pivotal feedback for ranking candidates and selecting the fittest structures to seed the next generation.

Existing methods predominantly evaluate the generated heuristic structures under a default parameter configuration $\theta_0$ implicitly provided by the LLM~\citep{liu2024evolution, qiu2026algoevo}. We argue that this convention severely compromises the fidelity of \textbf{structural fitness evaluation} in LHD, failing to reflect the true, intrinsic capability of the generated algorithmic structures. To ground this intuition, we conduct a motivational study by ranking 100 LLM-generated heuristics under both default and optimized parameter configurations. As illustrated in Figure~\ref{fig:rank_inversion}, a pervasive rank inversion phenomenon emerges: several heuristics that appear superior under default parameters are significantly outclassed once all candidates are properly tuned, and vice versa. This lack of fidelity affects the performance of LHD through two critical mechanisms:

\begin{figure}[t]
    \centering
    \includegraphics[width=0.92\linewidth]{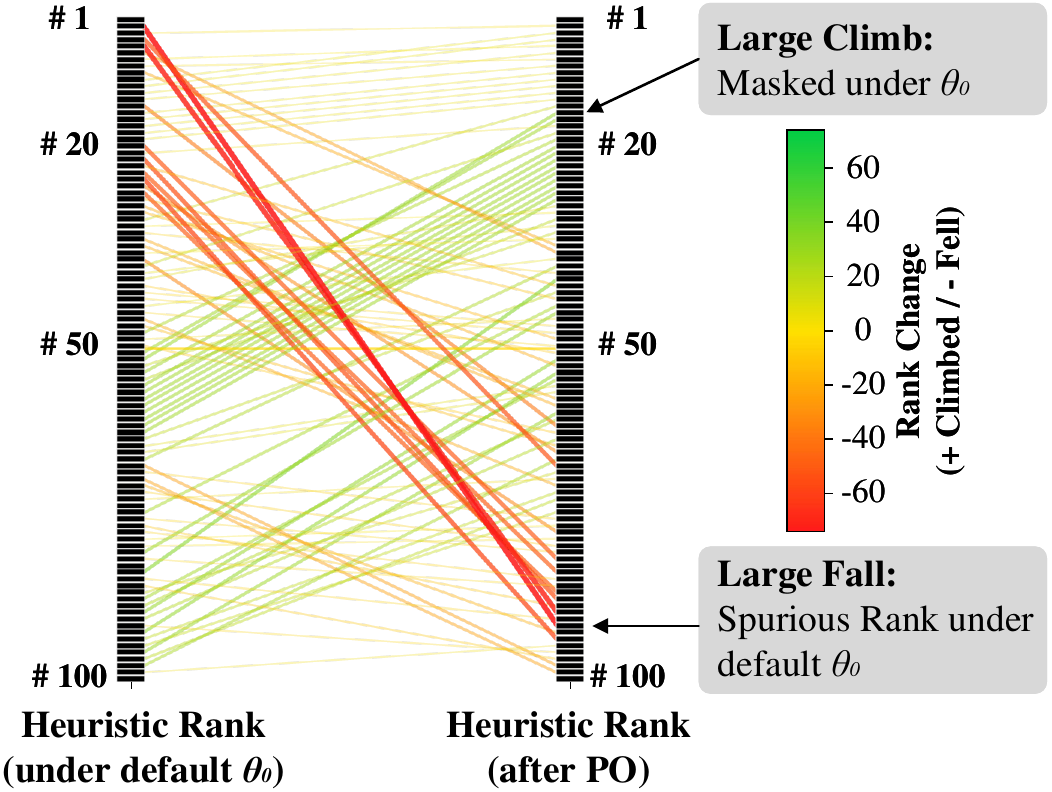}
    \caption{Empirical evaluation of 100 LLM-generated heuristics under default parameters $\theta_0$ versus optimized parameters $\theta^*$. The intensive crossing lines manifest a severe rank inversion phenomenon, demonstrating that default evaluations fail to reflect the true merit of heuristic structures.}
    \label{fig:rank_inversion}
\end{figure}

\begin{itemize}[itemsep=2pt, parsep=0pt, topsep=2pt]
    \item \textbf{Structural Potential Masking:} The true capability of a heuristic structure $h$ is governed by its performance under optimized parameters, denoted as $f^*(h)$~\citep{chen2026tide}. Evaluating it under $\theta_0$ yields a distorted fitness evaluation $f(h, \theta_0)$, which unfairly penalizes promising structures that are temporarily shackled by sub-optimal parameter settings.
    \item \textbf{Noise Amplification in Induction:} In advanced LHD paradigms that incorporate knowledge induction or reflection over historical exploration to guide the search~\citep{hu2025partition, ye2024reevo}, this evaluation noise is catastrophically amplified. The LLM misinterprets parameter-induced deficiencies as inherent structural flaws, thereby codifying flawed design rules into its prompt knowledge base and misdirecting subsequent search directions.
\end{itemize}

We advocate that \textbf{in-the-loop Parameter Optimization (PO) is a necessity} to approximate the true capability $f^*(h)$ of heuristic structures, enhancing structural fitness evaluation fidelity and mitigating both of the aforementioned pathologies. However, given the massive volume of candidate heuristics and the large-scale nature of problem instances, performing exhaustive parameter tuning for each candidate triggers a prohibitive computational explosion~\citep{van2024loophpo}, rendering PO practically intractable.

To break this computational bottleneck, this paper focuses on reducing the intrinsic cost of the evaluation itself. We introduce Online Instance Space Analysis (OISA), a lightweight, framework-agnostic, and feature-free plugin that makes in-the-loop PO affordable. OISA dynamically profiles evaluation data during the LHD process, filters out redundant problem instances, and extracts a representative \textit{coreset}. By reducing evaluation cost while preserving the essential evaluation characteristics of the original instance set, OISA makes any PO-driven fidelity enhancement remarkably affordable across diverse LHD workflows. In summary, our contributions are as follows:

\begin{itemize}[itemsep=2pt, parsep=0pt, topsep=2pt]
    \item We conceptualize and mathematically formalize the parameter-induced evaluation bias in LHD, showing that default parameters yield deceptive ranking signals. We thus advocate in-the-loop PO as a fundamental necessity for faithful structural evaluation.
    
    \item We propose OISA, a framework-agnostic, cost-saving plugin that identifies representative instances while preserving the evaluation fidelity of the full set of instances. By mitigating the computational bottleneck of candidate evaluation, OISA enables affordable PO in LHD. Crucially, its purely data-driven nature allows it to be applied seamlessly across diverse LHD tasks without requiring domain-specific prior knowledge.

    \item We integrate OISA into three representative LHD frameworks and evaluate it across three distinct tasks. Empirical results demonstrate that OISA reduces evaluation costs by up to 40\% while maintaining or even enhancing end-to-end heuristic design performance.
\end{itemize}

\section{Related Work}

\subsection{Parameter Optimization in LHD}
Recent LHD studies have shifted from jointly evolving complete heuristics toward decoupling heuristic structures and their associated parameters~\citep{shojaee2025llmsr}. Representative methods, such as LLaMEA-HPO~\citep{van2024loophpo}and HSEvo~\citep{dat2025hsevo}, incorporate PO into the search loop and demonstrate that appropriate parameter adaptation can improve heuristic search performance. However, existing studies primarily treat PO as an auxiliary exploration mechanism to compensate for LLMs' limited capabilities in numerical optimization~\citep{wang2026good}. In contrast, we argue that PO is also an effective tool for improving the fidelity of structural fitness evaluation, as fixed-parameter evaluation may introduce deceptive ranking signals. Furthermore, while prevailing methods acknowledge that in-the-loop PO introduces substantial computational cost, they typically leave this bottleneck unresolved as an open limitation~\citep{chen2026tide}. We directly address this challenge via OISA, thereby reducing the intrinsic evaluation cost and making PO-driven fidelity enhancement computationally affordable for LHD.

\subsection{Instance Coreset Selection}
Instance coreset selection aims to identify representative subsets from large instance sets to reduce computational cost while preserving essential characteristics of the original set. Classical approaches, including redundancy-reduction methods such as FCNN~\citep{angiulli2005fast} and noise-filtering techniques such as ENN~\cite{ENN1972} and IB3~\cite{aha1991instance}, have been widely studied in supervised learning and algorithm evaluation settings~\cite {wilson2000reduction}. However, these methods typically operate as static, offline preprocessing procedures and rely heavily on predefined feature representations and task-specific knowledge~\cite{garcia2012prototype, mirzasoleiman2020coresets}. Such assumptions limit their applicability in LHD, where target domains are often novel and reliable instance features may be unavailable or expensive to construct. This motivates the need for a feature-free coreset selection method. Our OISA follows this principle by inferring instance relationships directly from accumulated evaluation feedback during LHD, enabling online coreset refinement and reducing evaluation cost while preserving heuristic evaluation fidelity.

\section{Structural Fitness Evaluation Fidelity in LHD}

\subsection{Parameter-Induced Bias in Structural Evaluation}

In LHD, LLMs are primarily deployed to optimize the algorithmic structures of heuristics~\citep{zheng2025monte}. By analyzing historical candidates and their associated fitness scores, the LLM infers effective design patterns to generate improved variants. Consequently, the fitness evaluation, as a search signal, is critical to effectively driving the heuristic discovery loop~\citep{zhang2024understanding}.

For a given design task, the fitness of a configured heuristic is conventionally evaluated as the expected objective value over a target instance set $\mathcal{I}$:
\begin{equation}
    f(h,\theta) = \frac{1}{|\mathcal{I}|} \sum_{I\in\mathcal{I}} f(h,\theta,I),
    \label{eq:expectation}
\end{equation}
where $h$ denotes the heuristic structure, $\theta$ represents its parameter configuration, and $\Theta_h$ is the corresponding parameter space. Without loss of generality, we assume a minimization objective throughout this paper, where lower objective values imply superior performance.

To accurately isolate the intrinsic quality of a heuristic structure $h$ from the confounding effects of parameter tuning, its structural fitness should ideally be defined under an optimal parameter configuration $\theta^*(h)$:
\begin{equation}
    f^*(h) = f(h,\theta^*(h)),
\end{equation}
where $\theta^*(h) = \arg\min_{\theta\in\Theta_h}f(h,\theta)$ represents the optimal parameter setting tailored to structure $h$.

Existing LHD frameworks, however, typically evaluate heuristics using a single default configuration $\theta_0$ implicitly provided by the LLM~\citep{liu2025eohs}, yielding an observed fitness $\tilde{f}(h) = f(h,\theta_0)$. Because $\theta_0$ is unoptimized for newly generated structures, this proxy introduces a severe \textit{parameter-induced evaluation bias}:
\begin{equation}
    \epsilon(h) = f(h, \theta_{0}) - f^*(h).
\end{equation}
Since $f^*(h)$ bounds the optimal performance capability of structure $h$, it follows that $\epsilon(h){\ge}0$, where $\epsilon(h)$ quantifies the performance penalty caused strictly by parameter mismatch rather than structural inadequacy. Standard evaluation pipelines thus inevitably conflate structural efficacy with parameter sub-optimality.

To characterize how this bias distorts the search loop, consider two candidate structures $h_A$ and $h_B$ with an intrinsic performance gap: $\Delta^* = f^*(h_A) - f^*(h_B)$. Under single-point evaluation, the observed performance gap deviates to:
\begin{equation}
    \tilde{\Delta} = \tilde{f}(h_A) - \tilde{f}(h_B) = \Delta^* + \left(\epsilon(h_A) - \epsilon(h_B)\right).
\end{equation}
When the differential bias $|\epsilon(h_A){-}\epsilon(h_B)|$ eclipses the true structural gap $\Delta^*$, the observed ranking opposes the intrinsic utility of the structures. This triggers a rank inversion ($\tilde{\Delta} \cdot \Delta^*{<}0$), causing the search loop to discard promising structures. More critically, this distorted feedback corrupts the LLM's knowledge induction process, forcing it to misinterpret parameter-induced deficiencies as inherent structural flaws and codify flawed design rules. Crucially, because the magnitude of $\epsilon(h)$ introduced by the LLM-generated parameter configuration is uncontrollable during the search process, it cannot be compensated for statically, necessitating additional mechanisms to provide more faithful evaluation.

\subsection{Parameter Exploration for Fidelity Enhancement}

To mitigate the parameter-induced bias, a natural recourse is to optimize the parameter configuration alongside the heuristic structure~\citep{chen2026tide}. Although computing the exact global optimum $\theta^*(h)$ is practically intractable, a budget-limited approximation can be achieved via systematic parameter exploration within $\Theta_h$~\citep{dong2020bench}.

Let $\mathcal{P}$ denote a general PO procedure (e.g., random search, Latin Hypercube Sampling, or Bayesian optimization) operating under a computational budget $B$. The set of explored parameter configurations for structure $h$ is given by:
\begin{equation}
    \Omega_h(B) = \mathcal{P}(\Theta_h; B).
\end{equation}
By designating the LLM's default configuration as a baseline anchor within the search space (i.e., ensuring $\theta_0{\in}\Omega_h(B)$), the PO-enhanced evaluation can be formally framed as:
\begin{equation}
    f_{\mathrm{PO}}(h) = \min_{\theta\in\Omega_h(B)} \left( \frac{1}{|\mathcal{I}|} \sum_{I\in\mathcal{I}} f(h,\theta,I) \right).
\end{equation}
Under this formulation, $f_{\mathrm{PO}}(h)$ mathematically guarantees a monotonic tightening of the upper bound on $f^*(h)$ relative to the default evaluation, such that $f^*(h){\le}f_{\mathrm{PO}}(h){\le}\tilde{f}(h)$.

Supported by well-established consensus in hyperparameter optimization literature~\cite{bergstra2012random, feurer2019hyperparameter}, even a budget-constrained parameter exploration consistently drives substantial performance increments over un-tuned configurations. Consequently, by shifting from $\tilde{f}(h)$ to $f_{\mathrm{PO}}(h)$, the magnitude of the individual evaluation bias $\epsilon(h)$ is systematically compressed. This compression minimizes the differential bias $|\epsilon(h_A){-}\epsilon(h_B)|$, thereby mitigating the risk of rank inversions and safeguarding structural fitness evaluation fidelity.

This fidelity enhancement, however, introduces a severe computational penalty. Evaluating $B$ parameter configurations scales the evaluation complexity of a single heuristic structure from $\mathcal{O}(|\mathcal{I}|)$ to $\mathcal{O}(B|\mathcal{I}|)$. In iterative LHD workflows where hundreds of candidates are generated across generations, this multiplicative overhead creates a prohibitive computational bottleneck.

To alleviate this tension between evaluation fidelity and efficiency, numerous studies have focused on enhancing the optimization efficiency over parameter spaces to minimize the required budget $B$. In this work, we address the bottleneck from a complementary perspective by scaling down $|\mathcal{I}|$ to make any in-the-loop PO universally cheaper across diverse LHD frameworks, as elaborated in the following section.

\section{Online Instance Space Analysis (OISA)}

\begin{figure*}[t]
    \centering
    \includegraphics[width=0.9\textwidth]{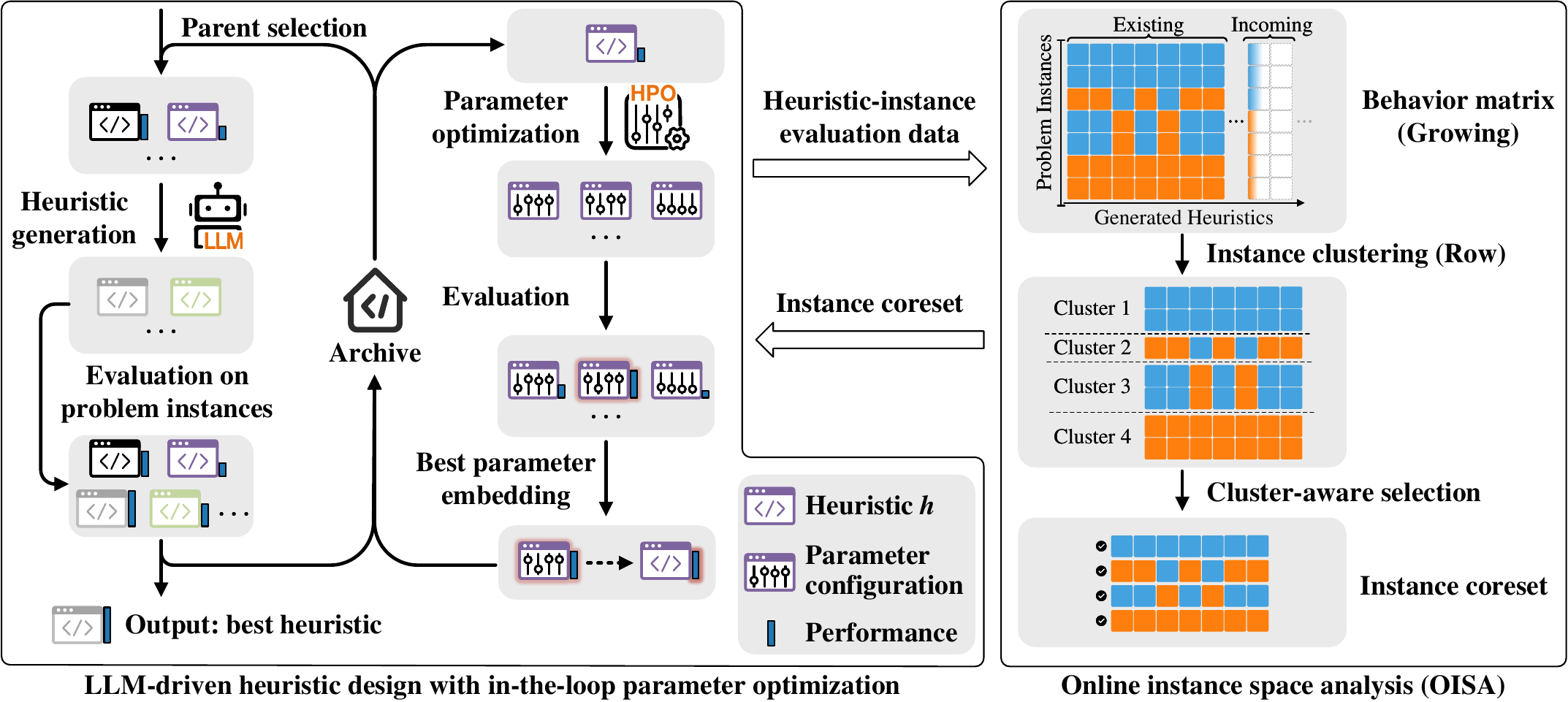}
    \caption{Workflow of the proposed OISA integrated into a general LHD framework with in-the-loop PO. Relying solely on naturally accumulated evaluation data from the standard LHD process, OISA profiles both candidate heuristics and problem instances without hand-crafted features. By operating on the resulting behavior matrix, OISA extracts a representative coreset to substitute the full instance set during evaluations, thereby eliminating the heavy computational bottleneck.}
    \label{fig:overall_framework}
\end{figure*}

\subsection{Motivation and Method Overview}
We aim to introduce coreset selection to identify a compact, representative subset $\mathcal{C}{\subset}\mathcal{I}$ ($|\mathcal{C}|{\ll}|\mathcal{I}|$), reducing the redundant evaluation cost. However, existing selection methods exhibit two fundamental limitations in the context of LHD:

\begin{itemize}
    \item \textbf{Predefined Feature Dependency:} Traditional methods rely heavily on predefined, domain-specific features and labels~\citep{bachem2017practical, hu2026beyond}. The quality of these hand-crafted attributes directly affects the effectiveness of instance selection, imposing an implicit upper bound on subsequent heuristic design. In novel or poorly understood domains where such features are unavailable, this dependency renders classical methods impractical.
    \item \textbf{Offline Preprocessing:} Instance selection is typically conducted as a one-off, offline preprocessing step prior to learning~\citep{killamsetty2021grad}. Any suboptimal selection made at this stage is irreversible, and a static coreset cannot adapt to the shifting behaviors of candidates generated during the search, leading to persistent misleading signals throughout the evolutionary design process.
\end{itemize}

To address these challenges, we propose OISA, \textbf{a feature-free, online, evaluation-saving plugin tailored for LHD}. As illustrated in Figure~\ref{fig:overall_framework}, OISA leverages emergent behavioral signals---the empirical performance responses of instances to candidate heuristics---to dynamically identify representative subsets.

At a high level, OISA reduces evaluation cost by eliminating behaviorally redundant instances while preserving the algorithmic design targets induced by the original training set. It achieves this by clustering instances based on their response patterns and performing cluster-aware instance selection, ensuring that the selected coreset $\mathcal{C}$ remains highly representative of $\mathcal{I}$ throughout the search.

\subsection{Behavioral Representation \& Dimension Reduction}

OISA represents each instance by its response patterns to generated heuristics. Let $\mathcal{I} = \{I_1, \dots, I_M\}$ denote the set of $M$ training instances, and $\mathcal{H} = \{h_1, \dots, h_n\}$ the archive of $n$ heuristics generated up to the current stage. Throughout the LHD process, OISA continuously intercepts and aggregates the naturally accumulated evaluation data to maintain a growing behavior matrix $\mathbf{R} \in \mathbb{R}^{M \times n}$, where $R_{i,j}$ denotes the performance of heuristic $h_j$ on instance $I_i$.

Each row of $\mathbf{R}$ represents the \emph{behavioral response vector} for a specific instance, capturing how it responds to a diverse set of heuristics. The central premise of OISA is that the intrinsic difficulty and structural properties of an instance are implicitly encoded within these response patterns. Consequently, instances exhibiting similar behavioral responses can be considered behaviorally redundant, making them suitable candidates for pruning to reduce evaluation costs.

However, directly operating on the raw matrix $\mathbf{R}$ becomes increasingly problematic as $n$ grows. First, the increasing dimensionality introduces computational cost and may reduce the reliability of subsequent instance similarity estimation. Second, because LLMs frequently generate structurally similar or marginally different heuristics, the columns of $\mathbf{R}$ often contain substantial behavioral redundancy. Treating all generated heuristics as equally informative dimensions may distort the behavioral representation and undermine downstream instance analysis.

To address these issues, we distill a compact set of \textit{anchor heuristics} $\mathcal{Z}{\subset}\mathcal{H}$ ($|\mathcal{Z}|{\ll} n$) whose performance profiles provide diverse behavioral coverage with minimal redundancy. The original behavior matrix is then restricted to these anchors, yielding the anchor-induced embedding:
\begin{equation}
\bar{\mathbf{R}}=\mathbf{R}_{:,\mathcal Z}
\in\mathbb{R}^{M\times|\mathcal Z|}.
\end{equation}

\textbf{Anchor Selection.} 
We first compute the Spearman rank correlation matrix $\mathbf{S}\in\mathbb{R}^{n\times n}$ over the columns of $\mathbf R$, where $S_{p,q}=\rho_s(\mathbf R_{:,p},\mathbf R_{:,q})$ measures the behavioral similarity between heuristics $h_p$ and $h_q$. Based on this correlation structure, we select anchors using a greedy maximum-volume criterion. Specifically, starting from the heuristic with the highest behavioral variance in $\mathcal{H}$, the anchor set $\mathcal{Z}$ is iteratively expanded by selecting the candidate that maximizes the log-determinant of the induced correlation submatrix:
\begin{equation}
    h^* = \arg\max_{h\in\mathcal{H}\setminus\mathcal{Z}} \log\det(\mathbf{S}_{\mathcal{Z}\cup\{h\}}).
    \label{eq:logdet}
\end{equation}
This criterion favors heuristics that provide complementary behavioral information with minimal redundancy. To adaptively determine the size of the anchor set, we quantify the marginal contribution of each candidate according to the determinant increment. Specifically, since $\mathbf{S}$ is a correlation matrix with $S_{h,h}=1$, the contribution of candidate heuristic $h$ can be efficiently computed using the Schur complement:
\begin{equation}
    d_h = 1 - \mathbf{s}_{h,\mathcal{Z}} \mathbf{S}_{\mathcal{Z}}^{-1} \mathbf{s}_{\mathcal{Z},h},
    \label{eq:dh}
\end{equation}
where $\mathbf{s}_{h,\mathcal{Z}}$ (and its transpose $\mathbf{s}_{\mathcal{Z},h}$) represents the cross-correlation vector between candidate $h$ and the selected anchors $\mathcal{Z}$. The quantity $d_h$ measures the residual behavioral diversity of $h$ that is not captured by the current anchor set. A larger $d_h$ indicates that $h$ introduces substantial additional behavioral information, whereas a smaller value suggests that its information is already captured by existing anchors. Therefore, the expansion terminates when all remaining candidates provide negligible additional information:
\begin{equation}
    \max_{h\in\mathcal{H}\setminus\mathcal{Z}}d_h < \epsilon.
\end{equation}
Following this residual diversity criterion, we set $\epsilon=0.2$ in our experiments, resulting in a compact and representative behavioral embedding $\bar{\mathbf{R}}$ for subsequent coreset selection. The implementation details and the rationale for parameter selection are deferred to Appendix C.

\subsection{Online Cluster-aware Coreset Selection}

\textbf{Behavior-based Clustering and Selection.} OISA performs cluster-aware instance selection on the anchor-induced behavioral embedding $\bar{\mathbf{R}}$ to construct a representative coreset $\mathcal{C}$ of a target size $|\mathcal{C}|$. Specifically, instances exhibiting similar behavioral responses are partitioned into disjoint groups, followed by a stratified selection of representatives from each cluster to form the final coreset $\mathcal C$. This design is tailored to preserve the behavioral diversity and distribution of the original instance set $\mathcal{I}$, even when the underlying instance distribution is unknown a priori. Crucially, OISA is modular and agnostic to the specific choice of clustering and intra-cluster sampling algorithms. This modular design allows OISA to flexibly accommodate different implementations without changing the underlying behavioral representation. In our implementation, we employ agglomerative clustering with cosine distance to measure instance similarity, and select the instances closest to each cluster center to form $\mathcal{C}$. The resulting coreset subsequently serves as a surrogate for the original instance set during heuristic evaluation, thereby reducing the cost of in-the-loop PO. The implementation details are deferred to Appendix D.

\textbf{Online Recalibration.} Unlike conventional offline coreset selection, OISA continuously adapts the selected coreset as new behavioral information emerges throughout the LHD process. Specifically, the anchor set $\mathcal Z$ is periodically refreshed by applying the anchor selection procedure to the union of previously selected anchors and newly generated heuristics. The cluster-aware selection is then re-triggered on the updated behavioral embedding.

To avoid unstable instance selection caused by insufficient behavioral diversity during the early search stages, OISA enforces a strict warm-up phase and does not immediately replace the original instance set with the extracted coreset. Specifically, we measure the fidelity of a candidate coreset $\mathcal{C}_t$ by comparing the heuristic rankings induced by $\mathcal{C}_t$ with the full instance set $\mathcal{I}$. Let $f_{\mathcal{C}_t}(h)$ and $f_{\mathcal{I}}(h)$ denote the fitness of heuristic $h$ evaluated on the coreset and the complete instance set at stage $t$, respectively. The ranking consistency is formally quantified by:
\begin{equation}
    \eta_t =
    \rho_s
    \left(
    \{f_{\mathcal{C}_t}(h)\}_{h\in\mathcal{H}_t},
    \{f_{\mathcal{I}}(h)\}_{h\in\mathcal{H}_t}
    \right),
\end{equation}
where $\rho_s(\cdot)$ denotes the Spearman rank correlation coefficient. The coreset is activated only when $\eta_t$ exceeds a predefined reliability threshold and remains stable across consecutive recalibration stages. This fidelity-driven activation mechanism prevents unreliable early-stage approximations from introducing misleading evaluation signals into the subsequent heuristic search.

\section{Experiments}
Our empirical evaluation aims to answer the following four research questions:
\begin{itemize}[itemsep=2pt, parsep=0pt, topsep=2pt]
    \item \textbf{RQ1 (Prevalence of Rank Inversion):} Is the parameter-induced evaluation bias a widespread pathology across diverse domains (serving as a detailed empirical substantiation for Figure~\ref{fig:rank_inversion})?

    \item \textbf{RQ2 (Main Results):} Can OISA mitigate the heavy computational cost introduced by in-the-loop PO while maintaining the final heuristic design performance across diverse LHD frameworks?
    
    \item \textbf{RQ3 (Trustworthiness of OISA):} Does the coreset extracted by OISA faithfully preserve the evaluation fidelity of the full instance set?
    
    \item \textbf{RQ4 (Ablation Study):} How do the individual components (i.e., Anchor Selection, Warm-up Phase, and Cluster-aware Selection) influence the overall effectiveness of OISA?
\end{itemize}

Additional statistical results and hyperparameter configurations are provided in Appendix B.

\subsection{Experimental Setup}

\textbf{Heuristic Design Tasks.} To draw broadly applicable conclusions, we conduct experiments across three distinct heuristic design tasks, comprising two classical combinatorial optimization problems and one control task:
\begin{itemize}[itemsep=2pt, parsep=0pt, topsep=2pt]
    \item \textbf{Capacitated Vehicle Routing Problem (CVRP):} An NP-hard routing problem where a fleet of uniform vehicles must service spatially distributed customers under strict capacity constraints. LHD aims to synthesize constructive heuristics that minimize total travel distance. Performance is evaluated by the optimality gap relative to high-quality solutions generated by the LKH-3 solver~\cite{helsgaun2017extension}.
    
    \item \textbf{Online Bin Packing (OBP):} A dynamic packing problem where items of varying sizes arrive sequentially and must be assigned to bins immediately. LHD seeks decision rules to maximize bin utilization, with performance measured by the excess ratio over the theoretical lower bound~\cite{martello1990lower}.
    
    \item \textbf{Lunar Lander Control (LLC):} A control task that manages the landing of a spacecraft from a high altitude onto a landing pad. LHD aims to design control policies that dynamically map continuous state observations to engine thrust actions. Performance is measured by the cumulative episodic reward, where an average score above $200$ signifies successful task completion~\cite{hu2025mles}.
\end{itemize}
Detailed instance specifications are provided in Appendix E.

\textbf{Base LHD Frameworks.} To demonstrate the framework-agnostic utility of OISA, we integrate it as a plugin into three representative LHD frameworks: EoH~\cite{liu2024evolution}, LLaMEA-HPO~\cite{van2024loophpo}, and HSEvo~\cite{dat2025hsevo}. For EoH, which natively operates without in-the-loop PO, we additionally construct its enhanced variant, EoH-PO, to quantify both the performance gains yielded by PO and its associated computational cost. For LLaMEA-HPO and HSEvo, which intrinsically embed parameter exploration within their search loops, we focus on evaluating OISA's capability to reduce evaluation cost while preserving their ultimate heuristic design efficacy.

\textbf{Implementation Details.} All experiments employ \texttt{gpt-4o-mini} as the underlying backbone LLM to drive heuristic generation. Critically, because our study is dedicated to evaluating the relative cost savings and performance maintenance of OISA when injected into a specific host framework—rather than conducting an absolute cross-framework benchmarking—all internal framework hyperparameters (such as LLM query budgets, parameter evaluation budgets per heuristic, and population sizes) are strictly anchored to the default recommended configurations specified in their respective original publications. For EoH-PO, we employ CMA-ES~\cite{hansen2016cma} to conduct in-the-loop parameter optimization with a budget limit of $B{=}30$ parameter trials per candidate structure. In OISA, the target coreset size is set to $|\mathcal{C}|{=}0.3{\cdot}|\mathcal{I}|$. All reported metrics are averaged over three independent runs to mitigate stochastic variability.

\subsection{Prevalence of Rank Inversion (RQ1)}

To empirically substantiate whether parameter-induced evaluation bias is a widespread pathology, we analyze historical heuristics generated during EoH search runs across all three design tasks. Specifically, for each task, we randomly sample 100 distinct LLM-generated heuristics and perform dedicated PO via CMA-ES. We then compare the relative performance rankings of these 100 heuristic structures evaluated under default parameters with those evaluated under their optimized parameters.

\begin{table}[htbp]
\centering
\small
\begin{tabular}{lccc}
\toprule
\textbf{Metric / Statistic} & \textbf{CVRP} & \textbf{OBP} & \textbf{LLC} \\ \midrule
Spearman's $\rho_s$  & 0.631 & 0.490 & 0.665 \\
Kendall's $\tau$  & 0.453 & 0.375 & 0.518 \\
Pairwise Inversion Rate & 27.4\% & 30.9\% & 24.1\% \\
Top-10 Inversion Count & 7/10 & 7/10 & 4/10 \\ \bottomrule
\end{tabular}
\caption{Rank inversion statistics under default vs. tuned evaluations across 100 heuristics per benchmark.}
\label{tab:motivation_results}
\end{table}

As shown in Table~\ref{tab:motivation_results}, rank inversion is a widespread issue that affects all tasks, significantly distorting both heuristic rankings and elite candidate selection. Overall, weak correlations (e.g., Spearman's $\rho_s{=}$0.490 on OBP) and high pairwise inversion rates (up to 30.9\%) confirm that default parameters fail to reflect the true potential of algorithmic structures. More critically for LHD, rank inversion severely undermines the selection of elite candidates, which provides an important signal guiding LHD optimization. Specifically, 70\%, 70\%, and 40\% of the top-10 heuristics evaluated under default parameters on CVRP, OBP, and LLC, respectively, are false positives that fall out of the elite set after parameter tuning.

These empirical findings confirm that evaluating heuristics solely under default parameters corrupts the fidelity of structural fitness evaluation. This risks prematurely discarding highly promising algorithmic structures while falsely promoting unpromising ones, thereby validating the fundamental necessity of in-the-loop parameter optimization in LHD.

\subsection{Main Results: Efficiency vs. Effectiveness (RQ2)}
\label{mainresults}

To assess OISA's capability to reduce evaluation costs while preserving heuristic design efficacy, we run all methods under both their native and OISA-plugged settings. Table~\ref{tab:evaluation_metrics} summarizes the end-to-end heuristic design performance alongside the corresponding evaluation cost (measured by the total number of instance evaluations).

\begin{table*}[h!]
\centering
\begin{tabular}{c l ccc cccl}
\toprule
\multirow{2}{*}{No.} & \multirow{2}{*}{Method} & \multicolumn{3}{c}{Performance} & \multicolumn{4}{c}{Evaluation Cost} \\
\cmidrule(r){3-5} \cmidrule(l){6-9}
 &  & CVRP ($\downarrow$) & OBP ($\downarrow$) & LLC ($\uparrow$) & CVRP & OBP & LLC & Average \\
\midrule
1 & EoH             & 0.2257 & 0.0097 & 198.74 & 481k  &  161k & 100k  & 247k  \\
2 & EoH-OISA        & 0.2182 & 0.0097 & 203.73 & 249k  &  104k & 61k  & 138k (-44.13\%) \\ \midrule
3 & EoH-PO         & 0.1995 & 0.0089 & 256.33 & 746k & 241k & 227k & 404k \\
4 & EoH-PO-OISA    & 0.1969 & 0.0088 & 255.91 & 363k & 170k & 127k & 220k (-45.63\%) \\
\midrule
5 & HSEvo           & 0.2213 & 0.0101 & 203.66 & 482k & 162k & 100k & 248k \\
6 & HSEvo-OISA      & 0.2120 & 0.0101 & 204.90 & 338k & 120k & 68k & 175k (-29.44\%)\\
\midrule
7 & LLaMEA-HPO      & 0.2239 & 0.0103 & 166.62 & 737k & 248k & 155k & 380k \\
8 & LLaMEA-HPO-OISA & 0.2211 & 0.0103 & 188.34 & 435k & 122k & 102k & 220k (-42.11\%)\\
\bottomrule
\end{tabular}
\caption{Performance and Evaluation Cost Comparison. Arrows ($\downarrow$ / $\uparrow$) indicate whether lower or higher values are preferred.}
\label{tab:evaluation_metrics}
\end{table*}

Two key empirical insights emerge from Table~\ref{tab:evaluation_metrics}:
\begin{itemize}[itemsep=2pt, parsep=0pt, topsep=2pt]
    \item \textbf{Impact of In-the-Loop PO:} EoH-PO achieves a remarkable performance leap over vanilla EoH, yielding performance improvements of 11.61\%, 8.25\%, and 28.98\% on CVRP, OBP, and LLC, respectively. This highlights the substantial performance boost enabled by in-the-loop PO, aligning with empirical findings reported for LLaMEA-HPO and HSEvo. However, this performance jump comes at a steep price, increasing evaluation costs by 55.09\% for CVRP and 127.00\% for LLC (No.~1 vs. No.~3). This sharp trade-off confirms that while in-the-loop PO is vital for unlocking peak performance in LHD, its severe computational overhead urgently requires efficient mitigation.

    \item \textbf{Universal and Lossless Cost Mitigation via OISA:} Across all evaluated frameworks, plugging in OISA consistently yields a 29.44\% to 45.63\% reduction in total instance evaluations. Crucially, this efficiency gain is achieved without performance degradation; the end-to-end heuristic design performance of OISA-equipped variants remains statistically on par with (and slightly surpasses) their full-evaluation counterparts. These findings demonstrate OISA's robust, framework-agnostic capability to deliver orthogonal computational savings, rendering in-the-loop PO both affordable and practical for LHD pipelines.
\end{itemize}

\subsection{Trustworthiness of OISA (RQ3)}

While the end-to-end results in Table~\ref{tab:evaluation_metrics} demonstrate that OISA does not compromise final heuristic performance, this subsection establishes the trustworthiness of OISA from a microscopic perspective. Specifically, we investigate whether the fitness evaluated over the coreset serves as a high-fidelity proxy for the true full instance set. Mirroring the evaluation protocol in RQ1, we employ the coreset to guide the parameter optimization for the 100 sampled heuristics per task, and compare the resulting rankings with those obtained under full-set evaluation.

\begin{table}[htbp]
\centering
\small
\begin{tabular}{lccc}
\toprule
\textbf{Metric / Statistic} & \textbf{CVRP} & \textbf{OBP} & \textbf{LLC} \\ \midrule
Spearman's $\rho_s$ & 0.960 & 0.905 & 0.885 \\
Kendall's $\tau$ & 0.844 & 0.776 & 0.747 \\
Pairwise Inversion Rate & 7.8\% & 10.3\% & 11.2\% \\
Top-10 Inversion Count & 1/10 & 2/10 & 2/10 \\ 
\bottomrule
\end{tabular}
\caption{Rank fidelity statistics under full-set vs. OISA coreset evaluations across 100 heuristics per benchmark.}
\label{tab:fidelity_results}
\end{table}

As shown in Table~\ref{tab:fidelity_results}, optimizing parameters on the OISA-extracted coreset achieves remarkable rank consistency relative to the full instance set. Across all three tasks, all evaluation metrics show substantial improvements over default-parameter evaluations in Table~\ref{tab:motivation_results}. Most critically, elite selection remains highly trustworthy under OISA: Top-10 inversions are kept to a minimal $10\%$ to $20\%$ across all benchmarks ($1/10$ on CVRP, $2/10$ on OBP and LLC). These empirical findings confirm that OISA preserves evaluation fidelity where it matters most, ensuring that search signals during LHD and in-the-loop PO remain uncorrupted while drastically reducing evaluation costs.

\subsection{Ablation Study (RQ4)}
We conduct an ablation study to verify the necessity of each constituent module within OISA. We anchor our controlled experiments on LLaMEA-HPO-OISA and evaluate the CVRP benchmark. To provide a holistic view, we evaluate both (1) end-to-end heuristic design performance and (2) the rank fidelity when using the variant-extracted coreset to guide parameter optimization across 100 sampled heuristics (mirroring the protocol in RQ1 and RQ3). The ablation results are summarized in Table~\ref{tab:ablation_results}. Specifically, we compare the complete OISA against three degraded variants:
\begin{itemize}[itemsep=2pt, parsep=0pt, topsep=2pt]
    \item \textbf{w/o Clustering}: Replaces cluster-aware selection with global selection across the instance set.
    \item \textbf{w/o Anchor Selection}: Bypasses anchor-based dimension reduction and relies directly on high-dimensional raw behavioral response vectors for coreset selection.
    \item \textbf{w/o Recalibration}: Retains the initial coreset statically throughout the entire search process without online recalibration.
\end{itemize}

\begin{table}[htbp]
\centering
\small
\setlength{\tabcolsep}{4pt}
\begin{tabular}{clcc}
\toprule
\textbf{No.} & \textbf{Variant} & \textbf{Performance} & \textbf{Spearman's $\rho_s$} \\
\midrule
1 & \textbf{Full OISA}                & \textbf{0.2211} & 0.960 \\
\midrule
2 & w/o Clustering                    & 0.2386 (+7.92\%) & 0.894 \\
3 & w/o Anchor                         & 0.2384 (+7.81\%)& 0.911 \\
4 & w/o Recalibration                 & 0.2418 (+9.34\%) & 0.855 \\
\bottomrule
\end{tabular}
\caption{Ablation results on CVRP. }
\label{tab:ablation_results}
\end{table}

\textbf{Effectiveness of Structural Clustering:} Replacing cluster-aware selection with unpartitioned global selection (No.~2) leads to a clear degradation in both final performance and rank correlation. This confirms that behavior-based clustering is essential for capturing the underlying instance distribution to extract a representative coreset, particularly when instances are heterogeneous.

\textbf{Necessity of Dimension Reduction via Anchor Selection:} Disabling anchor selection (No.~3) forces clustering and selection to operate directly on high-dimensional raw behavioral response vectors. Under this setup, cluster-aware selection suffers from two major drawbacks: first, redundant behaviors across similar candidate heuristics distort instance representations; second, the curse of dimensionality severely hinders similarity analysis, ultimately compromising the evaluation fidelity of the extracted coreset.

\textbf{Significance of Online Recalibration:} Disabling dynamic recalibration (No.~4) causes the most severe degradation in both end-to-end heuristic design performance and rank evaluation fidelity. A static initial coreset fails to adapt as candidate heuristics mature and evolve throughout the LHD process, allowing evaluation bias to accumulate over generations. This distribution drift ultimately corrupts feedback signals, misguiding both LLM-driven heuristic generation and parameter optimization.

In summary, these empirical results confirm that all constituent modules of OISA are structural necessities, functioning synergistically to maintain evaluation fidelity while reducing computational cost.

\section{Conclusion}

In this paper, we highlight the rank inversion problem that arises when evaluating candidate heuristics with default parameters in LLM-driven heuristic design (LHD), and advocate for in-the-loop parameter optimization (PO) to enhance the fidelity of evaluations of algorithmic structures. Crucially, we present Online Instance Space Analysis (OISA), a framework-agnostic and feature-free method that dynamically selects a representative coreset to mitigate the heavy computational burden of in-the-loop PO. Comprehensive experiments across three representative LHD frameworks and three benchmarks demonstrate that OISA preserves top-tier heuristic design performance while reducing overall computational cost by up to 45.6\%.

\section*{Acknowledgments}
The work described in this article was supported by the Research Grants Council of the Hong Kong Special Administrative Region, China (GRF Project No. CityU11217325)

\bibliography{aaai2027}


\clearpage                % 1. 确保双栏的正文内容在之前全部排版完毕
\onecolumn                % 2. 切换为单栏模式（会自动触发分页）
\appendix                 % 3. 启用附录格式

\setcounter{secnumdepth}{2}

% !TEX root = AnonymousSubmission2027.tex
% The comment above tells your LaTeX editor that 'main.tex' is the main entry point for compilation.

\section{Limitations, discussion, and future work}
\label{appendix_discussion}

\subsection{Limitations of response-based representation.}

OISA represents instances through their behavioral responses to candidate algorithms, providing a domain-agnostic mechanism for uncovering latent instance structures and enabling instance selection. However, this design implicitly relies on the quality of the response metric. In particular, the response of an algorithm on the same instance across multiple runs should be both \emph{stable} and \emph{accurate}. Otherwise, noisy or inconsistent responses may propagate through the OISA pipeline, distort the inferred instance structure, and ultimately degrade the effectiveness of downstream clustering, selection, and structure-aware search.

A representative counterexample is the use of algorithm runtime as a response metric. In practice, runtime is often highly sensitive to external factors such as hardware parallelism, system load, and resource contention. As a result, the same algorithm evaluated on the same instance may exhibit substantial variability across runs, leading to unreliable behavioral signals.

Therefore, when applying OISA, it is important to select response metrics that exhibit strong \emph{consistency} and \emph{robustness} to environmental variations. Suitable choices include solution quality, optimality gap, normalized objective values, and constraint violation measures. Such metrics are widely available in combinatorial optimization, planning, and scheduling domains, suggesting that the applicability of OISA remains broad despite this requirement.

\subsection{Discussion: why not surrogate models?}
Surrogate-assisted evolutionary computation is a standard approach for reducing evaluation cost in continuous optimization. However, its application to automated algorithm design in LES settings faces fundamental challenges.

First, LES operates in a highly discrete and non-smooth search space of programmatic code. Unlike continuous variables, program representations are extremely brittle: even a minor syntactic modification (e.g., changing a comparison operator) can lead to drastic semantic changes, including incorrect outputs or non-terminating execution. This violates the smoothness assumptions typically required by surrogate models and makes accurate fitness approximation difficult.

Second, representing LLM-generated programs as inputs to surrogate models (e.g., via abstract syntax trees or learned embeddings) introduces significant representation gaps and often fails to capture dynamic execution behaviors that are critical to performance. 

Third, evolutionary processes are known to exploit imperfections in surrogate models, leading to \emph{surrogate deception}, where candidate solutions achieve high predicted fitness but perform poorly under true evaluation. This issue is particularly severe in program synthesis, where adversarial code patterns can easily emerge.

In contrast, OISA-LES preserves the use of ground-truth execution while reducing evaluation cost through instance selection. By evaluating candidate algorithms on a dynamically maintained, representative subset of real instances, the framework avoids the need for surrogate approximation altogether, thereby eliminating representation mismatch and mitigating surrogate deception. At the same time, it retains the ability to detect invalid or unstable algorithm behaviors during actual execution.

\subsection{Future work: extending OISA beyond evaluation saving.}

In this work, OISA is deployed primarily as an evaluation-saving plugin, and the behavioral instance structure it uncovers is consumed internally to construct a representative coreset. We argue, however, that this behavioral structure is a valuable byproduct in its own right, and that its utility extends well beyond cost reduction.

A first promising direction is to leverage the behavior-based instance clusters to \emph{decompose} otherwise heterogeneous and poorly understood design objectives. In many domains, the target instance set implicitly mixes several latent regimes on which qualitatively different heuristics excel, so a single structure optimized against the aggregate objective is inevitably a compromise. Because OISA already partitions instances into behaviorally coherent clusters without hand-crafted features, these clusters offer a natural, data-driven scaffold for reformulating a monolithic objective as a set of regime-specific sub-objectives. This reframing paves the way for \emph{domain-specialized} heuristic design, in which the LHD loop discovers a portfolio of complementary structures---one tailored to each behavioral regime---together with a lightweight selector that routes an unseen instance to its most suitable heuristic.

A second direction is to feed the instance-space characterization back into the search process itself, rather than using it solely for evaluation. The behavioral embedding exposes which instances are currently discriminative among candidate structures and which have become saturated; such signals could drive a curriculum that progressively emphasizes the most informative instances, or a co-evolution scheme in which the evaluation set and the heuristic population adapt jointly. Realizing these directions would elevate OISA from a passive efficiency mechanism into an active driver of structural discovery, and we regard this as a compelling avenue for future study.

\section{Extended experimental results}
\label{Additional_experimental_results}

\subsection{Detailed experimental setup}
\label{detailed_exp_setting}

This subsection reports the detailed experimental configuration and hyperparameter settings used in all experiments. All methods were implemented in Python and executed on a single CPU (Intel i7-13700) with 64 GB of RAM. Table~\ref{parametersetting_LES} summarizes the shared hyperparameters setting for all baseline methods. Unless otherwise specified, identical settings were used across methods to control for confounding factors and ensure a fair comparison.

\begin{table}[h]
\centering

\begin{tabular}{ll}
\toprule
\textbf{Parameter Description}                                  & \textbf{Value}  \\ \midrule
Pool size                                                        & 10              \\
LLM version used in the evolutionary operators              & GPT-4o-mini     \\
LLM sampling temperature  & 1               \\
Maximum LLM queries & 2,000 \\
Recalibration interval & Every 200 LLM queries           \\ \bottomrule
\end{tabular}
\caption{Shared hyperparameter settings for all LES methods.}
\label{parametersetting_LES}
\end{table}

\begin{table}[h!]
\centering
\begin{tabular}{ll}
\toprule
\textbf{Parameter / Component}                                  & \textbf{Value / Choice}  \\ \midrule
\multicolumn{2}{l}{\textit{Engine Configuration}} \\
Recalibration interval                                           & 100 samples              \\
Warmup samples (before activation)                               & 200 samples              \\
Coreset ratio $\rho$                                             & 0.3 (30\%)               \\
Coreset selection strategy                                       & Centroid-nearest         \\
ARI stability threshold                                          & 0.9                      \\
ARI drop threshold (recalibration trigger)                       & 0.8                      \\
ARI stable patience                                              & 1                        \\ \midrule
\multicolumn{2}{l}{\textit{Anchor Selection (Greedy Volume Maximization)}} \\
Correlation metric                                               & Spearman                 \\
Volume threshold $\epsilon$ (VIF = 5.0)                          & 0.2                      \\ \midrule
\multicolumn{2}{l}{\textit{Clustering}} \\
Clustering algorithm                                             & Agglomerative            \\
Distance metric                                                  & Cosine                   \\
Linkage criterion                                                & Average                  \\
$K$ selection method                                             & Gap statistic (1-SE rule) \\ \bottomrule
\end{tabular}
\caption{OISA hyperparameter configuration and component choices used across all OISA-augmented methods.}
\label{tab:oisa_hyperparameters}
\end{table}

\begin{table}[h!]
\centering
\begin{tabular}{lll}
\toprule
\textbf{Method} & \textbf{Parameter} & \textbf{Value} \\ \midrule
\multirow{6}{*}{HsEvo} & Mutation rate & 0.5 \\
 & Harmony memory size & 5 \\
 & HMCR (memory consideration rate) & 0.7 \\
 & PAR (pitch adjustment rate) & 0.5 \\
 & Bandwidth & 0.2 \\
 & Max iterations (per parameter tuning) & 5 \\ \midrule
\multirow{3}{*}{LLaMEA-HPO}
 & LLM sample budget (per generation) & 100 \\
 & HPO trials (per heuristic) & 30 \\
 & Elitism & Enabled \\ \bottomrule
\end{tabular}
\caption{Method-specific hyperparameter settings.}
\label{tab:method_hyperparameters}
\end{table}

Table~\ref{tab:oisa_hyperparameters} presents the complete OISA hyperparameter configuration and component choices used across all OISA-augmented experimental arms (EoH-OISA, HsEvo-OISA, etc.). Table~\ref{tab:method_hyperparameters} summarizes the method-specific hyperparameters for each baseline evolutionary approach, following the default recommended parameter configurations from the literature. 

Importantly, all three tasks (CVRP, OBP, and LLC) used \textit{identical} parameter configurations for both OISA components (Table~\ref{tab:oisa_hyperparameters}) and method-specific settings (Table~\ref{tab:method_hyperparameters}), yet achieved consistently excellent results across all domains. This demonstrates that \textbf{the performance improvements are systematic and arise from the core algorithmic contributions rather than task-specific hyperparameter tuning}. The robustness of these configurations across diverse problem characteristics highlights the generalizability and practical applicability of our approach.

Due to the high cost of API calls in LLM-assisted evolutionary search, we follow prior work~\cite {liu2025eohs, yao2025multi} and report results from three independent runs to ensure robustness and reliability. To rigorously validate our findings despite the limited number of macro-runs, we provide detailed stability and statistical significance analyses in the following subsection.

\subsection{Empirical stability and instance-level statistical significance}
\label{app:stability_stats}

To evaluate the stability and reproducibility of the reported results, we analyze performance variability across independent runs and conduct instance-level statistical tests. Table~\ref{tab:ci95_training} reports the mean performance together with $95\%$ confidence intervals, computed as $\text{Mean} \pm 1.96 \cdot \text{SEM}$, where $\text{SEM}$ denotes the standard error of the mean.

\begin{table}[h]
\centering

\small
\begin{tabular}{lccc}
\toprule
\textbf{Method} & \textbf{CVRP} & \textbf{OBP} & \textbf{LLC} \\
\midrule
EoH (native)      & $0.2257 \pm 0.0030$ & $0.0096 \pm 0.0004$ & $198.74 \pm 9.54$ \\
EoH-OISA         & $0.2182 \pm 0.0116$ & $0.0097 \pm 0.0002$ & $203.73 \pm 3.99$ \\
\midrule
EoH-PO          & $0.1995 \pm 0.0107$ & $0.0089 \pm 0.0015$ & $256.33 \pm 33.91$ \\
EoH-PO-OISA     & $0.1969 \pm 0.0220$ & $0.0088 \pm 0.0005$ & $255.91 \pm 9.76$ \\
\midrule
HsEvo (native)    & $0.2213 \pm 0.0198$ & $0.0101 \pm 0.0001$ & $203.66 \pm 21.13$ \\
HsEvo-OISA       & $0.2120 \pm 0.0125$ & $0.0101 \pm 0.0002$ & $204.90 \pm 7.22$ \\
\midrule
LLaMEA-HPO (native) & $0.2239 \pm 0.0054$ & $0.0103 \pm 0.0002$ & $166.62 \pm 53.50$ \\
LLaMEA-HPO-OISA    & $0.2211 \pm 0.0064$ & $0.0102 \pm 0.0002$ & $188.34 \pm 42.82$ \\
\bottomrule
\end{tabular}
\caption{Training performance with 95\% confidence intervals across independent runs. Lower values indicate better performance for CVRP and OBP, while higher values are better for LLC.}
\label{tab:ci95_training}
\end{table}

Across all three tasks, the methods exhibit relatively low variability across independent runs, indicating stable optimization behavior despite the inherent stochasticity of LLM generative processes. This suggests that the observed performance characteristics are systematic rather than driven by isolated favorable runs.

To obtain a more fine-grained and statistically powerful comparison, we conduct instance-level paired Wilcoxon signed-rank tests comparing methods against their OISA-augmented counterparts. Specifically, we construct paired samples by averaging the performance of each instance across independent runs. The non-parametric Wilcoxon test is then applied to these paired instance-level mean scores to evaluate whether the median difference is statistically significant. This approach leverages the large number of instances (240 for CVRP, 80 for OBP, 50 for LLC) to provide strong statistical power at the instance level.

\begin{table}[h]
\centering

\small
\begin{tabular}{lccc}
\toprule
\textbf{Comparison} & \textbf{CVRP} & \textbf{OBP} & \textbf{LLC} \\
\midrule
EoH (native) vs EoH-OISA         & $5.60 \times 10^{-5}$ (***) & $0.785$ (n.s.) & $0.836$ (n.s.) \\
EoH-PO vs EoH-PO-OISA         & $0.033$ (*)                 & $0.996$ (n.s.) & $0.889$ (n.s.) \\
LLaMEA-HPO (native) vs LLaMEA-HPO-OISA & $0.021$ (*)           & $0.975$ (n.s.) & $0.169$ (n.s.) \\
\bottomrule
\end{tabular}
\caption{Instance-level paired Wilcoxon signed-rank test comparing methods with their OISA-augmented versions. Significance levels: * $p < 0.05$, ** $p < 0.01$, *** $p < 0.001$, n.s.\ = not significant ($p \ge 0.05$).}
\label{tab:wilcoxon_training}
\end{table}

The results in Table~\ref{tab:wilcoxon_training} reveal task-dependent significance patterns. On CVRP, OISA produces statistically significant improvements in the instance-level ranking for EoH-based methods ($p < 0.001$ for EoH native, $p < 0.05$ for EoH-PO) and LLaMEA-HPO ($p < 0.05$), indicating that the coreset-based acceleration preserves or even enhances search effectiveness on this heterogeneous routing task. On OBP and LLC, the differences are not statistically significant across all comparisons, which is highly favorable in our context: it explicitly establishes that OISA successfully preserves the search quality of the base method while delivering substantial evaluation savings (as reported in the main text). The lack of significant degradation, coupled with the dramatic reduction in instance evaluations, robustly validates our core claim that OISA effectively eliminates redundant evaluations without compromising the reliability or effectiveness of the evolutionary search process.

Overall, these results provide empirical evidence that the advantages reported in the main paper are statistically meaningful and reproducible under independent runs, despite the inherent stochasticity of LLM-assisted evolutionary search.

\subsection{Computational cost-benefit of OISA (wall-clock time analysis)}
\label{app:cost_benefit}

Beyond its effectiveness, OISA is explicitly designed to be computationally lightweight. Its overhead arises primarily from basic matrix computations and array operations on the behavioral response matrix, resulting in marginal cost relative to the dominant bottlenecks of LHD: LLM-driven code generation and algorithm evaluation on instances. To quantify this computational cost-benefit, we profile the wall-clock time consumed by different components of the OISA-augmented framework. Table~\ref{tab:time_breakdown} provides a detailed breakdown of execution time on the CVRP task, averaged across multiple independent runs.

\begin{table}[h]
\centering
\small
\begin{tabular}{lcccccr}
\toprule
\textbf{Component} & \multicolumn{2}{c}{\textbf{EoH-OISA}} & \multicolumn{2}{c}{\textbf{EoH-PO-OISA}} & \multicolumn{2}{c}{\textbf{LLaMEA-HPO-OISA}} \\
\cmidrule(lr){2-3} \cmidrule(lr){4-5} \cmidrule(lr){6-7}
 & Time & \% & Time & \% & Time & \% \\
\midrule
\multicolumn{7}{l}{\textit{Evaluation \& Generation}} \\
\quad Algorithm evaluation    & 11669.7s & 93.7\% & 12741.2s & 86.2\% & 6791.7s & 87.5\% \\
\quad Supplementary evaluation & 766.6s   & 6.2\%  & 2025.7s  & 13.7\% & 945.4s & 12.2\% \\
\midrule
\multicolumn{7}{l}{\textit{OISA Overhead (Total)}} \\
\quad \textbf{Total} & \textbf{14.8s} & \textbf{0.12\%} & \textbf{13.5s} & \textbf{0.09\%} & \textbf{20.7s} & \textbf{0.27\%} \\
\quad -- Anchor selection     & 6.16s & 0.05\% & 5.15s & 0.03\% & 11.08s & 0.14\% \\
\quad -- Feature extraction   & 0.79s & 0.01\% & 0.67s & 0.00\% & 1.46s & 0.02\% \\
\quad -- Clustering           & 5.22s & 0.04\% & 4.40s & 0.03\% & 5.23s & 0.07\% \\
\quad -- Coreset selection    & 2.68s & 0.02\% & 3.32s & 0.02\% & 2.95s & 0.04\% \\
\midrule
\textbf{Total execution time} & \multicolumn{2}{c}{\textbf{12451.1s}} & \multicolumn{2}{c}{\textbf{14780.5s}} & \multicolumn{2}{c}{\textbf{7757.8s}} \\
\midrule
\multicolumn{7}{l}{\textit{Evaluation Savings}} \\
\quad Coreset saving          & \multicolumn{2}{c}{46.1\%} & \multicolumn{2}{c}{60.0\%} & \multicolumn{2}{c}{38.1\%} \\
\quad Net saving              & \multicolumn{2}{c}{37.4\%} & \multicolumn{2}{c}{48.4\%} & \multicolumn{2}{c}{30.5\%} \\
\bottomrule
\end{tabular}
\caption{Wall-clock time breakdown of OISA-augmented methods on CVRP (average across runs). OISA overhead is negligible compared to the massive reduction in evaluation time achieved through coreset-based acceleration.}
\label{tab:time_breakdown}
\end{table}

As shown in Table~\ref{tab:time_breakdown}, the operations for updating anchor algorithms, recalibrating instance clusters, and greedily selecting core instances are computationally inexpensive. The total OISA overhead accounts for less than $0.3\%$ of the overall execution time across all methods---negligible compared to the dominant cost of algorithm evaluation. Crucially, the computational overhead of OISA does not scale with the intrinsic evaluation cost of the target design task. Its algorithmic complexity is tied exclusively to the dimensions of the anchor-induced behavioral matrix (typically $M \times |\mathcal{Z}|$ where $M \approx 240$ and $|\mathcal{Z}| \approx 10$). Consequently, as the target task becomes more computationally demanding to evaluate (e.g., requiring complex environmental simulations or large-scale routing optimization), the relative overhead of OISA shrinks even further.

The supplementary evaluation cost (ranging from 6.2\% to 13.7\% across methods) arises from re-evaluating a subset to maintain the integrity of the behavioral matrix for the next recalibration. It is important to clarify that this portion of evaluation is not additional overhead introduced by OISA---these evaluations would naturally occur during the normal LHD process regardless. OISA's contribution lies in eliminating a much larger portion of unnecessary evaluations through coreset selection. As a result, this overhead is far outweighed by the evaluation savings: OISA achieves 30.5\% to 48.4\% net instance evaluation savings across the three methods, translating to thousands of seconds saved in routing simulation time. 

Furthermore, owing to its domain-agnostic (feature-free) nature combined with its extreme computational efficiency, OISA operates as a highly practical \textit{fail-safe} mechanism suitable for diverse problem settings. In a worst-case scenario where a dataset lacks structural redundancy and no redundant instances can be filtered, integrating OISA introduces merely a negligible computational penalty (less than $0.2\%$ overhead). Conversely, even in such non-redundant cases, the latent structural insights it dynamically uncovers remain highly valuable for guiding specialized algorithm design. Thus, integrating OISA consistently benefits the overall algorithm design process---either through direct evaluation acceleration or structural knowledge discovery---while imposing minimal computational burden.

\subsection{Necessity of Cluster-aware Selection}
\label{app:cluster_aware_necessity}

This subsection empirically validates two core claims: (1) cluster-aware selection is the essential mechanism for constructing a representative coreset, and (2) the choice of specific clustering algorithms and within-cluster sampling methods is secondary. To this end, we conduct a comparative experiment mirroring the evaluation protocol established in RQ3.

Specifically, we compare \textbf{Global} (structure-blind) versus \textbf{Cluster-aware} coreset selection on an independent CVRP dataset. The Global family applies three selection strategies (random, centroid, and uniform) directly across the full instance pool. In contrast, the Cluster-aware family applies the same strategies within individual clusters and unions the selected subsets. We instantiate Cluster-aware selection with two clustering algorithms: Agglomerative (cosine metric + Gap statistic) and ElbowKMeans (Euclidean metric + elbow method). All variants extract a $10\%$ coreset ($24$ out of $240$ instances).

\begin{table}[h]
\centering
\small
\resizebox{\textwidth}{!}{%
\begin{tabular}{llccc}
\toprule
\textbf{Family} & \textbf{Selection} & \textbf{Spearman's $\rho_s$ ($\uparrow$)} & \textbf{Kendall's $\tau$ ($\uparrow$)} & \textbf{Pairwise Inversion Rate (\%, $\downarrow$)} \\
\midrule
\multirow{3}{*}{Global} & random & 0.7611 & 0.5920 & 20.4 \\
 & centroid & 0.7947 & 0.6153 & 19.2 \\
 & uniform & 0.8263 & 0.6617 & 16.9 \\
\midrule
\multirow{3}{*}{Cluster-aware (Agglo)} & random & 0.7468 & 0.5787 & 21.1 \\
 & centroid & 0.8952 & 0.7289 & 13.5 \\
 & uniform & 0.9000 & 0.7264 & 13.7 \\
\midrule
\multirow{3}{*}{Cluster-aware (KMeans)} & random & 0.7639 & 0.5927 & 20.4 \\
 & centroid & 0.8714 & 0.7035 & 14.8 \\
 & uniform & 0.8517 & 0.6762 & 16.2 \\
\bottomrule
\end{tabular}%
}
\caption{Coreset selection fidelity: Global vs. Cluster-aware strategies at 10\% retention (CVRP, 24/240 instances).}
\label{tab:coreset_fidelity_ratio01}
\end{table}

As shown in Table~\ref{tab:coreset_fidelity_ratio01}, Cluster-aware selection consistently outperforms Global selection across all evaluation metrics. The best Global variant (uniform) achieves Spearman's $\rho_s = 0.8263$ with a $16.9\%$ pairwise inversion rate. In comparison, the top-performing Cluster-aware methods (Agglomerative/uniform: $\rho_s = 0.9000$, $13.7\%$; Agglomerative/centroid: $\rho_s = 0.8952$, $13.5\%$) deliver a \textbf{9\% relative boost} in rank correlation and \textbf{19\% fewer pairwise inversions}. Crucially, both Agglomerative and ElbowKMeans algorithms yield comparable performance within the Cluster-aware family (all centroid/uniform combinations achieve $\rho_s > 0.850$), confirming that the choice of clustering algorithm is secondary---\textit{any reasonable clustering partition suffices as long as stratified allocation is enforced}.

This advantage is most pronounced for centroid and uniform sampling strategies. While Global/centroid and Global/uniform select geometrically representative instances, they remain blind to the underlying distribution of behavioral regimes. Consequently, when minority regimes occupy compact regions of the feature space, they are systematically undersampled, causing \textit{regime starvation}---the collapse of ranking signals among underrepresented groups. Cluster-aware allocation mitigates this by enforcing a proportional budget per cluster, thereby guaranteeing minority regime representation. In contrast, random selection exhibits smaller differences between Global and Cluster-aware setups ($\rho_s \approx 0.75$ for both), as unguided sampling fails to reliably capture minority regimes under a tight $10\%$ retention budget regardless of stratification.

In summary, these empirical findings confirm that cluster-aware selection is the essential mechanism for constructing a representative coreset that maintains trustworthy proxy rankings, whereas the specific choices of clustering algorithms and within-cluster sampling procedures remain flexible, modular design options.

\section{Anchor Selection via Greedy Volume Maximization}
\label{app:anchor}

As LHD progresses, the archive of generated heuristics grows continuously, and the number of candidate columns $n$ in the behavioral response matrix $\mathbf{R} \in \mathbb{R}^{M \times n}$ increases accordingly. Directly using all $n$ heuristics as dimensions for downstream instance clustering introduces two fundamental challenges:

\begin{itemize}[itemsep=2pt, parsep=0pt, topsep=2pt]
    \item First, the escalating dimensionality incurs mounting computational cost and may degrade the reliability of instance similarity estimation in high-dimensional spaces (the curse of dimensionality).

    \item Second, because LLMs frequently produce structurally similar or syntactically varied but behaviorally redundant heuristics, the columns of $\mathbf{R}$ often contain substantial redundancy. Treating every generated heuristic as an equally informative dimension risks distorting the behavioral representation and undermining the fidelity of instance structure discovery.
\end{itemize}

Therefore, we seek to compress the behavioral response vectors while preserving their discriminative power. Specifically, we aim to identify a compact \emph{anchor set} $\mathcal{Z} \subset \mathcal{H}$ of representative heuristics such that the anchor-induced embedding $\bar{\mathbf{R}} \in \mathbb{R}^{M \times |\mathcal{Z}|}$ (where each row is an instance's response to the anchors alone) retains the essential behavioral structure of the full matrix $\mathbf{R}$, but with dramatically reduced dimensionality ($|\mathcal{Z}| \ll n$). The downstream clustering and coreset selection then operate on this compact embedding rather than the full high-dimensional space.

\subsection{The Volume Maximization Principle}
\label{app:anchor_principle}

Our anchor selection strategy rests on a geometric principle: we select a subset of heuristics whose behavioral profiles are \emph{maximally diverse} in the sense that they span the largest possible volume in the space of behavioral responses. Intuitively, if two heuristics exhibit nearly identical performance rankings across all instances (high correlation), one is redundant for characterizing instance structure; conversely, heuristics with uncorrelated or weakly correlated profiles provide complementary views of the instance space and should both be retained as anchors.

\paragraph{Lift the redundancy analysis into the Spearman rank correlation space}
Working directly with the raw performance matrix $\mathbf{R}$ is problematic for two reasons:

\begin{itemize}[itemsep=2pt, parsep=0pt, topsep=2pt]
    \item First, instances of varying intrinsic difficulty yield scores on vastly different scales: a hard instance may produce uniformly low scores (near zero or negative infinity for failed heuristics), while an easy instance yields consistently high scores. Measuring redundancy via Euclidean distance or covariance in this raw space conflates scale differences with true behavioral differences, obscuring the latent structure.

    \item  Second, raw scores are brittle under monotone transformations of the objective (e.g., log-scaling or rank-based normalization), which are common in optimization benchmarks.
\end{itemize}

To address these issues, we lift the redundancy analysis into the \emph{Spearman rank correlation space}. For any pair of heuristics $h_i, h_j$, their Spearman correlation $S_{ij}$ measures the similarity of their \emph{relative rankings} across instances, discarding absolute score magnitudes. This makes the redundancy measure invariant to monotone rescalings and robust to outliers, failed evaluations ($-\infty$), and heterogeneous instance difficulties. Columns with zero variance (e.g., heuristics that fail on every instance) are automatically isolated with zero off-diagonal correlation and excluded from the anchor set. The Spearman correlation matrix $\mathbf{S} \in \mathbb{R}^{n \times n}$ thus provides a geometry-agnostic, \textbf{scale-free} lens through which to assess behavioral diversity.

\paragraph{Volume as a diversity measure.}
Given the correlation matrix $\mathbf{S}$, we quantify the diversity of an anchor set $\mathcal{Z}$ by the \emph{determinant} of its induced submatrix $\mathbf{S}_{\mathcal{Z}}$:
\begin{equation}
    \text{Diversity}(\mathcal{Z}) = \det(\mathbf{S}_{\mathcal{Z}}).
\end{equation}
Geometrically, $\det(\mathbf{S}_{\mathcal{Z}})$ measures the $|\mathcal{Z}|$-dimensional volume of the parallelepiped spanned by the anchor profiles in correlation space. When $\det(\mathbf{S}_{\mathcal{Z}}) = 0$, the anchors are linearly dependent (redundant); when it is maximal, they are maximally orthogonal (independent). Because determinants can become vanishingly small as $|\mathcal{Z}|$ grows, we equivalently maximize the log-determinant,
\begin{equation}
    J(\mathcal{Z}) = \log\det(\mathbf{S}_{\mathcal{Z}}),
    \label{eq:logdet_objective}
\end{equation}
which is numerically stable and admits a clean submodular structure: $J$ is a monotone submodular function over the ground set $\mathcal{H}$, meaning that the marginal gain of adding a new anchor diminishes as the set grows. This submodularity justifies a greedy selection strategy: at each step, we add the heuristic that maximizes the marginal increase in $J$, and the greedy solution provably achieves a $(1 - 1/e)$-approximation to the optimal fixed-size subset~\cite{nemhauser1978analysis}.

Our formulation thus casts anchor selection as a \emph{maximum-volume subset selection} problem in Spearman correlation space, solved via greedy maximization of $\log\det(\mathbf{S}_{\mathcal{Z}})$.

\subsection{Greedy Selection with Incremental Cholesky Updates}
\label{app:anchor_algorithm}

A naive implementation of the greedy algorithm would recompute $\log\det(\mathbf{S}_{\mathcal{Z} \cup \{h\}})$ from scratch for every candidate $h$ at every iteration, requiring a full matrix factorization per candidate at cost $\mathcal{O}(|\mathcal{Z}|^3)$. For $n$ candidates and $|\mathcal{Z}|$ iterations, this yields a prohibitive $\mathcal{O}(n |\mathcal{Z}|^4)$ total cost. We avoid this bottleneck by exploiting the \emph{incremental Cholesky decomposition}, which allows us to update the log-determinant in $\mathcal{O}(|\mathcal{Z}|^2)$ per candidate.

\paragraph{Incremental residual variance.}
At each iteration, we maintain the Cholesky factorization $\mathbf{S}_{\mathcal{Z}} = \mathbf{L}\mathbf{L}^{\top}$ of the current anchor submatrix, where $\mathbf{L}$ is a lower-triangular matrix of size $|\mathcal{Z}| \times |\mathcal{Z}|$. When considering appending a candidate $h$, the augmented submatrix is
\begin{equation}
    \mathbf{S}_{\mathcal{Z} \cup \{h\}} = \begin{bmatrix} \mathbf{S}_{\mathcal{Z}} & \mathbf{s}_{\mathcal{Z},h} \\ \mathbf{s}_{h,\mathcal{Z}}^{\top} & S_{h,h} \end{bmatrix},
\end{equation}
where $\mathbf{s}_{\mathcal{Z},h}$ is the correlation vector between $h$ and the current anchors, and $S_{h,h} = 1$ (since $\mathbf{S}$ is a correlation matrix). The marginal gain in log-determinant is governed entirely by the \emph{residual variance} (Schur complement)
\begin{equation}
    d_h = S_{h,h} - \mathbf{w}^{\top}\mathbf{w},
    \label{eq:residual_variance}
\end{equation}
where $\mathbf{w}$ is obtained by solving
\begin{equation}
    \mathbf{L}\mathbf{w} = \mathbf{s}_{\mathcal{Z}, h}
    \label{eq:forward_sub}
\end{equation}
via forward substitution (cost $\mathcal{O}(|\mathcal{Z}|^2)$). The log-determinant then updates as
\begin{equation}
    \log\det(\mathbf{S}_{\mathcal{Z} \cup \{h\}}) = \log\det(\mathbf{S}_{\mathcal{Z}}) + \log d_h.
\end{equation}
Thus, the marginal gain is simply $\log d_h$. Since $\mathbf{S}$ is a correlation matrix with unit diagonal, $d_h \in [0,1]$ measures the fraction of $h$'s variance that is \emph{orthogonal} to the span of $\mathcal{Z}$: $d_h \to 1$ indicates a fully independent profile (high information gain), while $d_h \to 0$ indicates near-complete redundancy. Selecting the candidate with maximum $d_h$ is equivalent to maximizing $\log d_h$ and thus to the greedy step for the volume objective.

Once $h^*$ is selected, the Cholesky factor is extended in place by appending a new row:
\begin{equation}
    \mathbf{L}_{\text{new}} = \begin{bmatrix} \mathbf{L} & \mathbf{0} \\ \mathbf{w}^{\top} & \sqrt{d_{h^*}} \end{bmatrix},
\end{equation}
avoiding any re-factorization of the existing block. This incremental update reduces the per-candidate cost from $\mathcal{O}(|\mathcal{Z}|^3)$ to $\mathcal{O}(|\mathcal{Z}|^2)$, and the total cost of anchor selection from $\mathcal{O}(n |\mathcal{Z}|^4)$ to $\mathcal{O}(n |\mathcal{Z}|^3)$.

\paragraph{Initialization: seed with maximum behavioral variance.}
The greedy process is initialized by selecting the heuristic with the highest \emph{behavioral variance} across instances:
\begin{equation}
    h_0 = \arg\max_{h \in \mathcal{H}} \operatorname{Var}_i(R_{i,h}),
\end{equation}
where $\operatorname{Var}_i(\cdot)$ denotes variance over the instance index $i$. High behavioral variance indicates that a heuristic strongly discriminates among instances—precisely the property we wish to preserve in the anchor-induced embedding. Starting with such a heuristic ensures that the first axis of $\bar{\mathbf{R}}$ captures the most prominent direction of behavioral variation, providing a stable foundation for subsequent greedy augmentation. The initial Cholesky factor is simply $\mathbf{L} = [\sqrt{S_{h_0, h_0}}] = [1]$.

\paragraph{Self-sizing stopping rule.}
At each iteration, we select the candidate with the largest residual variance:
\begin{equation}
    h^* = \arg\max_{h \in \mathcal{H} \setminus \mathcal{Z}} d_h.
\end{equation}
The greedy expansion terminates when the best available residual falls below a threshold $\epsilon$:
\begin{equation}
    d_{h^*} < \epsilon,
\end{equation}
signaling that no remaining heuristic contributes a materially new direction. This yields a \emph{self-sizing} anchor set: rather than fixing $|\mathcal{Z}|$ a priori, the size adapts to the intrinsic dimensionality of the observed behavioral space. Because $d_h$ is a conditional variance (the residual after projecting onto the current anchor span), it is monotonically non-increasing as $\mathcal{Z}$ grows: adding anchors can only reduce the unexplained variance of remaining candidates. Thus, once the maximum residual drops below $\epsilon$, it remains below, and the stopping rule is well-defined without backtracking. Algorithm~\ref{alg:anchor} formalizes the complete procedure.

\begin{algorithm}[t]
\caption{Incremental Cholesky Anchor Selection}
\label{alg:anchor}
\begin{algorithmic}[1]
\REQUIRE Correlation matrix $\mathbf{S}\in\mathbb{R}^{n\times n}$; threshold $\epsilon$
\ENSURE Anchor set $\mathcal{Z}$
\STATE $h_0 \gets \arg\max_h \operatorname{Var}_i(R_{i,h})$ \quad // seed with the highest behavioral-variance heuristic
\STATE $\mathcal{Z} \gets \{h_0\}$; \quad $\mathbf{L} \gets [\sqrt{S_{h_0,h_0}}]$
\WHILE{$\mathcal{H}\setminus\mathcal{Z} \neq \emptyset$}
    \FORALL{$h \in \mathcal{H} \setminus \mathcal{Z}$}
        \STATE solve $\mathbf{L}\mathbf{w} = \mathbf{S}_{\mathcal{Z},h}$ \quad (forward substitution)
        \STATE $d_h \gets S_{h,h} - \mathbf{w}^{\top}\mathbf{w}$
    \ENDFOR
    \STATE $h^* \gets \arg\max_h d_h$
    \IF{$d_{h^*} < \epsilon$}
        \STATE \textbf{break} \quad // no new independent direction remains
    \ENDIF
    \STATE $\mathbf{L} \gets \begin{bmatrix} \mathbf{L} & \mathbf{0} \\ \mathbf{w}^{\top} & \sqrt{d_{h^*}} \end{bmatrix}$; \quad $\mathcal{Z} \gets \mathcal{Z} \cup \{h^*\}$
\ENDWHILE
\RETURN $\mathcal{Z}$
\end{algorithmic}
\end{algorithm}

\subsection{Threshold Justification via the Variance Inflation Factor}
\label{app:anchor_threshold}

The threshold $\epsilon$ is the only free parameter of the anchor selection procedure, and we fix it from first principles rather than tuning it empirically. Since $\mathbf{S}$ is a correlation matrix with unit diagonal, the residual variance can be rewritten as
\begin{equation}
    d_h = 1 - R^2_{h\mid\mathcal{Z}},
\end{equation}
where $R^2_{h\mid\mathcal{Z}}$ is the \emph{coefficient of determination} from regressing candidate $h$'s response profile onto the span of the selected anchors $\mathcal{Z}$. This coefficient measures the fraction of $h$'s variance that is \emph{linearly explained} by the anchors: $R^2 = 0$ indicates complete independence, while $R^2 = 1$ indicates perfect redundancy (collinearity).

The reciprocal of the residual variance is exactly the \emph{variance inflation factor} (VIF), a standard diagnostic for multicollinearity in regression analysis~\cite{marquardt1970generalized, o2007caution}:
\begin{equation}
    \text{VIF}_h = \frac{1}{d_h} = \frac{1}{1 - R^2_{h\mid\mathcal{Z}}}.
\end{equation}
The VIF quantifies how much the variance of a regression coefficient is ``inflated'' due to correlation with other predictors. In our context, it measures how redundant a candidate heuristic is with respect to the anchor set. Our stopping rule $d_{h^*} < \epsilon$ is therefore equivalent to
\begin{equation}
    \text{VIF}_{h^*} > \frac{1}{\epsilon},
\end{equation}
i.e., ``halt once every remaining candidate has VIF exceeding $1/\epsilon$ against the anchor set.''

This reformulation allows us to borrow well-established statistical thresholds from the regression diagnostics literature. The standard guidelines are:
\begin{itemize}
    \item $\text{VIF} < 5$ ($R^2 < 0.8$): acceptable, low to moderate collinearity;
    \item $5 \le \text{VIF} < 10$ ($0.8 \le R^2 < 0.9$): moderate collinearity, warrants attention;
    \item $\text{VIF} \ge 10$ ($R^2 \ge 0.9$): severe collinearity, problematic for inference.
\end{itemize}
We adopt the lower threshold of the moderate-collinearity regime and set $\epsilon = 0.2$, corresponding to $\text{VIF} = 5$ and $R^2 = 0.8$. Under this threshold, a heuristic is admitted as an anchor only if the best remaining candidate is less than $80\%$ linearly explained by the current anchor set—a statistically principled cutoff that balances compactness with discriminative power.

\paragraph{Why $\epsilon = 0.2$ is not aggressive.}
It is worth noting that the natural cutoff lies well below the midpoint $d_h = 0.5$. Because the correlation between a candidate and the anchor span is $R = \sqrt{1 - d_h}$ (not $1 - d_h$), a residual of $d_h = 0.5$ still corresponds to $R \approx 0.71$, indicating substantial correlation. Redundancy only becomes ``severe'' (by the VIF criterion) once $d_h \lesssim 0.19$ (i.e., $R \ge 0.9$). This square-root relationship means that a seemingly small $\epsilon = 0.2$ is in fact the statistically principled operating point, not an overly aggressive one. Setting $\epsilon$ much higher (e.g., $\epsilon = 0.5$) would admit highly correlated heuristics and inflate the anchor set unnecessarily; setting it much lower (e.g., $\epsilon = 0.1$, corresponding to $\text{VIF} = 10$) would only capture near-perfect redundancy, missing opportunities for meaningful dimensionality reduction.

\subsection{Empirical Self-Sizing and Computational Complexity}
\label{app:anchor_complexity}

\paragraph{Empirical anchor count.}
To verify that the VIF-grounded threshold $\epsilon = 0.2$ yields reasonable anchor set sizes in practice, we ran the uncapped greedy algorithm offline on the complete behavioral matrices from three independent EoH-PO runs on CVRP ($M = 240$ instances, $n \approx 80$--$100$ candidate heuristics per run). Table~\ref{tab:eps-anchors} reports the resulting anchor counts for a range of $\epsilon$ values.

\begin{table}[h!]
\centering

\begin{tabular}{cccccc}
\toprule
$\epsilon$ & VIF & $R$ & Run 1 & Run 2 & Run 3 \\
\midrule
0.30 & 3.3 & 0.84 & 5 & 5 & 4 \\
0.25 & 4.0 & 0.87 & 7 & 5 & 6 \\
\textbf{0.20} & \textbf{5.0} & \textbf{0.89} & \textbf{12} & \textbf{8} & \textbf{11} \\
0.18 & 5.6 & 0.91 & 17 & 11 & 14 \\
0.15 & 6.7 & 0.92 & 24 & 20 & 21 \\
0.12 & 8.3 & 0.94 & 39 & 34 & 36 \\
0.10 & 10.0 & 0.95 & 55 & 47 & 51 \\
\bottomrule
\end{tabular}
\caption{Self-sized anchor count $|\mathcal{Z}|$ for varying $\epsilon$, measured on three independent CVRP EoH-PO runs. $\text{VIF} = 1/\epsilon$; $R = \sqrt{1-\epsilon}$ is the tolerated correlation with the anchor span. Our operating point ($\epsilon = 0.2$, $\text{VIF} = 5$) is highlighted.}
\label{tab:eps-anchors}
\end{table}

The anchor count is remarkably stable across runs at a fixed $\epsilon$ (standard deviation $\lesssim 2$), despite the fact that the candidate pools differ substantially in size and composition. This stability reflects an intrinsic behavioral dimensionality of the CVRP instance space: the residual-decay curve is essentially invariant to the candidate-pool size, depending instead on the instance set and the diversity of behavioral modes it elicits.

Our choice $\epsilon = 0.2$ self-sizes to roughly $8$--$12$ anchors across runs. For comparison, an overly permissive threshold $\epsilon = 0.3$ (VIF $= 3.3$, $R = 0.84$) yields only $4$--$5$ anchors, risking loss of discriminative power, while an overly strict threshold $\epsilon = 0.1$ (VIF $= 10$, $R = 0.95$) yields $47$--$55$ anchors, defeating the purpose of dimensionality reduction. The VIF-grounded $\epsilon = 0.2$ strikes the intended balance: it discards redundant heuristics (those with $R^2 \ge 0.8$ against the anchor span) while retaining all behaviorally distinct directions.

\paragraph{Computational complexity.}
The incremental Cholesky formulation ensures that anchor selection is computationally negligible relative to heuristic evaluation. Given a Cholesky factor $\mathbf{L}$ of size $|\mathcal{Z}| \times |\mathcal{Z}|$, computing the residual variance $d_h$ for a single candidate (Eqs.~\ref{eq:forward_sub}--\ref{eq:residual_variance}) requires one forward substitution of cost $\mathcal{O}(|\mathcal{Z}|^2)$. Evaluating all $n$ remaining candidates in a single greedy step thus costs $\mathcal{O}(n|\mathcal{Z}|^2)$. The self-sizing property ensures that $|\mathcal{Z}|$ remains small (typically $8$--$12$ for our benchmarks), so the total cost of anchor selection is dominated by the $\mathcal{O}(n|\mathcal{Z}|^3)$ accumulation over greedy steps—negligible compared to a single heurWistic evaluation on $M = 240$ CVRP instances, which involves solving $240$ constrained vehicle-routing problems.

By contrast, a naive implementation that recomputes $\log\det(\mathbf{S}_{\mathcal{Z} \cup \{h\}})$ from scratch via full Cholesky factorization for every candidate at every step would cost $\mathcal{O}(n|\mathcal{Z}|^3)$ \emph{per greedy step}, yielding a total complexity of $\mathcal{O}(n|\mathcal{Z}|^4)$—a factor of $|\mathcal{Z}|$ slower. The incremental update thus provides a critical efficiency gain, making anchor selection a negligible overhead even when invoked repeatedly during online recalibration.

\section{Methodology Details of Online Cluster-aware Coreset Selection}
\label{app:coreset}

This appendix provides the complete technical specification of OISA's cluster-aware coreset selection and online recalibration mechanisms. The overarching goal is to construct and maintain a compact subset of instances—a \emph{coreset} $\mathcal{C} \subset \mathcal{I}$—that preserves the behavioral diversity and distribution of the full instance set while reducing evaluation cost. By preserving these properties, heuristics evaluated on the coreset exhibit rankings and relative performance differences that closely approximate those on the full set, ensuring that the evolutionary search remains guided by reliable fitness signals even under aggressive instance subsampling.

Throughout, instances are represented by their rows in the anchor-induced embedding $\bar{\mathbf{R}}\in\mathbb{R}^{M\times|\mathcal{Z}|}$, constructed as described in Appendix~\ref{app:anchor}.

\subsection{The Cluster-aware Selection Principle}
\label{app:cluster_aware_principle}

The central challenge in coreset construction is ensuring that the selected subset remains representative across the \emph{heterogeneous behavioral regimes} of the instance space. Instances often exhibit qualitatively different responses to algorithmic design choices: some may favor greedy strategies, others may reward exploration, and still others may expose fragility to specific heuristic components. If the coreset fails to preserve the prevalence and diversity of these regimes, the fitness landscape observed during accelerated evaluation will systematically deviate from the true landscape over the full set, biasing the search toward heuristics that excel only on over-represented regimes while neglecting globally superior designs.

\paragraph{The cluster-aware stratified allocation principle.}
To address this, OISA adopts a \emph{cluster-aware stratified sampling} strategy. The instance set is first partitioned into $K$ behavioral clusters $\{\mathcal{C}_k\}_{k=1}^K$, where instances within each cluster exhibit similar responses to the anchor heuristics (as measured by a distance metric in the anchor-induced embedding space $\bar{\mathbf{R}}$). This clustering exposes the latent structure of the instance space, revealing which instances belong to the same behavioral regime.

Once clusters are identified, coreset budget is allocated \emph{proportionally} to cluster size: from each cluster $\mathcal{C}_k$, we select exactly $\lceil \rho \cdot |\mathcal{C}_k| \rceil$ instances, where $\rho$ is a global retention fraction (we use $\rho = 0.3$ across all experiments). This ensures that each behavioral regime contributes to the coreset in proportion to its true prevalence in $\mathcal{I}$:
\begin{equation}
    \frac{|\mathcal{C}_k^{\mathrm{core}}|}{|\mathcal{C}|} = \frac{\lceil \rho \cdot |\mathcal{C}_k| \rceil}{\sum_{j=1}^K \lceil \rho \cdot |\mathcal{C}_j| \rceil} \approx \frac{|\mathcal{C}_k|}{M}.
\end{equation}
This proportional allocation is the critical mechanism for preserving the statistical distribution of the original instance set. Minority regimes are guaranteed representation at their natural prevalence (no under-sampling), and majority regimes are prevented from dominating the coreset (no over-representation). The fitness landscape observed over $\mathcal{C}$ thus remains a faithful approximation of the landscape over $\mathcal{I}$.

\paragraph{The clustering and sampling methods are secondary.}
It is important to emphasize what the principle above does and does not depend on. The representativeness guarantee is provided by the \emph{stratification itself}: once the instance set is partitioned into behavioral regimes and budget is allocated proportionally, each regime is protected against both under- and over-representation regardless of \emph{how} the partition was obtained or \emph{which} instances are drawn within each regime. Concretely, the two components that instantiate the principle are interchangeable design choices rather than load-bearing contributions:
\begin{itemize}[itemsep=2pt, topsep=2pt]
    \item \textbf{The clustering method} may be any algorithm that recovers behaviorally coherent regimes---the distance metric, linkage rule, and number-of-clusters criterion can be swapped freely, since the principle only requires that instances within a group respond similarly to design choices.
    \item \textbf{The within-cluster sampling method} may be any rule that draws a representative subset without systematic bias toward outliers or boundary cases---centroid-nearest, uniform-random, or difficulty-balanced selection all satisfy this, differing only in variance, not in the distributional guarantee.
\end{itemize}
The essential contribution of OISA is thus \emph{recognizing that behavioral structure must be explicitly preserved} during subsampling, and that cluster-aware proportional allocation is the mechanism that achieves it. The specific clustering and sampling procedures are implementation details; we describe the concrete instantiation used in our experiments next. Section~\ref{app:cluster_aware_necessity} provides empirical validation of these claims through a controlled ablation study, confirming that cluster-aware allocation is essential while clustering and sampling choices remain interchangeable.

\subsection{Instantiation Used in Our Experiments}
\label{app:clustering_detail}

Having established that the clustering and sampling procedures are freely replaceable, we now specify the concrete choices used throughout our experiments. Partitioning the instance set into behavioral regimes requires (1) a distance metric that captures behavioral similarity, (2) a clustering algorithm that produces a partition, and (3) a method for determining the number of clusters $K$; the coreset is then populated by (4) a within-cluster sampling rule.

\paragraph{Distance metric: cosine distance.}
We measure instance similarity using the cosine distance between their anchor-induced response vectors:
\begin{equation}
    D(I_i, I_j) = 1 - \frac{\bar{\mathbf{R}}_{i,:}\cdot \bar{\mathbf{R}}_{j,:}}{\lVert \bar{\mathbf{R}}_{i,:}\rVert\,\lVert \bar{\mathbf{R}}_{j,:}\rVert}.
    \label{eq:cosine_distance}
\end{equation}
Cosine distance focuses on the \emph{direction} of the response vectors (i.e., the relative ordering of heuristics on each instance) rather than their magnitude, making it invariant to scale differences across instances. This is critical for comparing instances of varying intrinsic difficulty: a hard instance may yield uniformly low scores, while an easy instance yields high scores, but if the \emph{ranking} of heuristics is similar, they belong to the same behavioral regime.

\paragraph{Clustering algorithm: agglomerative clustering.}
Given the pairwise distance matrix $\mathbf{D} \in \mathbb{R}^{M \times M}$, we apply hierarchical agglomerative clustering with \emph{average linkage}. At each merge step, the distance between two clusters $\mathcal{C}_a$ and $\mathcal{C}_b$ is defined as
\begin{equation}
    d(\mathcal{C}_a, \mathcal{C}_b) = \frac{1}{|\mathcal{C}_a||\mathcal{C}_b|} \sum_{i \in \mathcal{C}_a} \sum_{j \in \mathcal{C}_b} D(I_i, I_j).
\end{equation}
Average linkage balances compactness and separation, avoiding the extreme behaviors of single linkage (chaining) and complete linkage (crowding).

\paragraph{Automatic $K$ selection via the Gap statistic.}
We adopt the Gap statistic~\citep{tibshirani2001estimating}, a well-established method from statistical cluster validation that compares the observed clustering quality against a null reference distribution. For each candidate $K \in \{2, 3, \dots\}$, we compute the \emph{within-cluster dispersion}
\begin{equation}
    W_K = \sum_{k=1}^{K} \frac{1}{2|\mathcal{C}_k|} \sum_{i,j \in \mathcal{C}_k} D(I_i, I_j),
\end{equation}
and generate $R=10$ reference datasets by drawing instance embeddings uniformly from the bounding box of the observed data. Each reference dataset is re-clustered using the same agglomerative procedure, yielding reference dispersions $W_K^{*(r)}$. The Gap statistic is
\begin{equation}
    \mathrm{Gap}(K) = \frac{1}{R}\sum_{r=1}^{R} \log W_K^{*(r)} - \log W_K.
\end{equation}
We select the smallest $K$ satisfying the \emph{1-standard-error rule}:
\begin{equation}
    \mathrm{Gap}(K) \ge \mathrm{Gap}(K+1) - s_{K+1},
\end{equation}
where $s_{K+1}$ is the standard error of $\log W_{K+1}^{*}$ across the $R$ reference datasets, scaled by $\sqrt{1 + 1/R}$. This rule favors parsimony: it selects the smallest $K$ whose gap is statistically indistinguishable from the next best. If no $K$ satisfies the rule, we fall back to $\arg\max_K \mathrm{Gap}(K)$.

\paragraph{Within-cluster sampling: centroid-nearest selection.}
Within each cluster we adopt \textbf{centroid-nearest selection} as a simple, deterministic rule. For each cluster $\mathcal{C}_k$, we compute the centroid $\boldsymbol{\mu}_k = \frac{1}{|\mathcal{C}_k|} \sum_{I_i \in \mathcal{C}_k} \bar{\mathbf{R}}_{i,:}$ and select the $\lceil \rho \cdot |\mathcal{C}_k| \rceil$ instances closest to it under Euclidean distance. This biases selection toward the ``core'' of each behavioral regime, avoiding outliers at cluster boundaries, and yields reproducible, low-variance subsets.

Algorithm~\ref{alg:coreset} formalizes the complete coreset extraction procedure.

\begin{algorithm}[h]
\caption{Cluster-aware Coreset Selection}
\label{alg:coreset}
\begin{algorithmic}[1]
\REQUIRE Instance clusters $\{\mathcal{C}_k\}_{k=1}^{K}$, embeddings $\bar{\mathbf{R}} \in \mathbb{R}^{M \times |\mathcal{Z}|}$, core fraction $\rho$
\ENSURE Coreset $\mathcal{C}$
\STATE Initialize $\mathcal{C} \gets \emptyset$
\FOR{$k = 1$ \TO $K$}
    \STATE $\boldsymbol{\mu}_k \gets \frac{1}{|\mathcal{C}_k|} \sum_{I_i \in \mathcal{C}_k} \bar{\mathbf{R}}_{i,:}$ \quad // cluster centroid
    \STATE $n_k \gets \lceil \rho \cdot |\mathcal{C}_k| \rceil$ \quad // coreset budget for cluster $k$
    \FOR{$I_i \in \mathcal{C}_k$}
        \STATE $d_i \gets \| \bar{\mathbf{R}}_{i,:} - \boldsymbol{\mu}_k \|_2$ \quad // distance to centroid
    \ENDFOR
    \STATE $\mathcal{C}_k^{\mathrm{core}} \gets$ the $n_k$ instances in $\mathcal{C}_k$ with smallest $d_i$
    \STATE $\mathcal{C} \gets \mathcal{C} \cup \mathcal{C}_k^{\mathrm{core}}$
\ENDFOR
\RETURN $\mathcal{C}$
\end{algorithmic}
\end{algorithm}

\subsection{Online Recalibration and Stability Monitoring}
\label{app:recalibration}

OISA operates as a \emph{co-evolving} plugin: as new heuristics are generated and evaluated, the behavioral structure of the instance space becomes progressively clearer, necessitating periodic updates to the anchor set, clustering, and coreset.

\paragraph{Recalibration schedule.}
After an initial warm-up phase of $N_0$ observed evaluations, the OISA enters a recalibration cycle. Every subsequent $N_0$ evaluations, OISA triggers a full recalibration:
\begin{enumerate}[leftmargin=*, itemsep=2pt, topsep=2pt]
    \item Re-run anchor selection (Appendix~\ref{app:anchor}) on the enlarged archive of observed heuristics, yielding an updated anchor set $\mathcal{Z}_t$.
    \item Rebuild the anchor-induced embedding $\bar{\mathbf{R}}_t$ using the new anchors.
    \item Re-cluster instances using the procedure in Appendix~\ref{app:clustering_detail}, obtaining a new partition $\{\mathcal{C}_k^{(t)}\}_{k=1}^{K_t}$.
    \item Extract a fresh coreset $\mathcal{C}_t$ via the centroid-based method (Algorithm~\ref{alg:coreset}).
\end{enumerate}
The recalibration interval $N_0$ is chosen to balance responsiveness (adapting to newly discovered behavioral patterns) and stability (avoiding excessive churn in the coreset).

\paragraph{Stability monitoring via the Adjusted Rand Index.}
To prevent premature or unstable acceleration, OISA monitors the \emph{stability} of the cluster partition across consecutive recalibrations. Let $\mathcal{L}_t$ and $\mathcal{L}_{t-1}$ denote the cluster assignment vectors at recalibration rounds $t$ and $t-1$. We compute the Adjusted Rand Index (ARI) between them:
\begin{equation}
    \mathrm{ARI}(\mathcal{L}_t, \mathcal{L}_{t-1}) = \frac{\text{Index} - \text{Expected Index}}{\max(\text{Index}) - \text{Expected Index}},
\end{equation}
where the index counts pairs of instances assigned to the same or different clusters in both partitions, adjusted for chance agreement. ARI ranges from $-1$ (no agreement beyond chance) to $+1$ (perfect agreement), with values near 0 indicating random correspondence.

\paragraph{Activation and deactivation criteria.}
OISA transitions between two evaluation regimes based on partition stability:
\begin{itemize}[leftmargin=*, itemsep=2pt, topsep=2pt]
    \item \textbf{Accelerated regime}: Candidate heuristics are evaluated on the coreset $\mathcal{C}_t$ instead of the full set $\mathcal{I}$, reducing evaluation complexity from $\mathcal{O}(M)$ to $\mathcal{O}(|\mathcal{C}_t|)$.
    \item \textbf{Full-set regime}: Candidate heuristics are evaluated on the entire instance set $\mathcal{I}$ to ensure robust clustering and prevent bias.
\end{itemize}

The OISA activates acceleration when the partition has been stable for at least one recalibration cycle:
\begin{equation}
    \mathrm{ARI}(\mathcal{L}_t, \mathcal{L}_{t-1}) \ge \tau_{\mathrm{stab}} = 0.9.
\end{equation}
Once accelerated, if stability later degrades below a lower threshold,
\begin{equation}
    \mathrm{ARI}(\mathcal{L}_t, \mathcal{L}_{t-1}) < \tau_{\mathrm{drop}} = 0.8,
\end{equation}
the OISA reverts to full-set evaluation until stability is re-established. This \emph{hysteresis} mechanism (two thresholds rather than one) prevents rapid oscillation between regimes when the ARI hovers near the boundary.

The threshold $\tau_{\mathrm{stab}} = 0.9$ is a conventional indicator of strong agreement in clustering validation~\cite{santos2009use}, while the gap $\tau_{\mathrm{drop}} = 0.8$ provides a 0.1-unit buffer to dampen sensitivity to minor perturbations.

\paragraph{Supplementary evaluation for recalibration.}
When operating in the accelerated regime, newly generated heuristics are evaluated only on the coreset $\mathcal{C}_t$, leaving their performance on the frozen instances $\mathcal{I} \setminus \mathcal{C}_t$ unknown. To maintain the integrity of the behavioral matrix $\mathbf{R}$ for the next recalibration, OISA performs \emph{supplementary evaluation} at the end of each cycle: a subset of top-performing, structure-distinct heuristics (selected after deduplication) that survived the evolutionary selection but have incomplete behavioral profiles are re-evaluated on the full instance set. This ensures that anchor selection and clustering in round $t+1$ operate on complete, high-quality behavioral data, preventing degradation from partial observations.

The supplementary cost is at most $K \cdot M$ instance evaluations per cycle, which is negligible compared to the $N_0 \cdot M$ evaluations that would be required under full-set evaluation throughout the cycle. For instance, with $N_0 = 200$, $K=40$, and $M=240$, supplementary evaluation adds $40 \times 240 = 9{,}600$ evaluations, whereas full-set evaluation would cost $200 \times 240 = 48{,}000$—an overhead of only 20\% for preserving structural fidelity.

\paragraph{Complexity.}
A single recalibration cycle incurs:
\begin{itemize}[leftmargin=*, itemsep=2pt, topsep=2pt]
    \item Anchor selection: $\mathcal{O}(n |\mathcal{Z}|^2)$ for $n$ archived heuristics, $|\mathcal{Z}| \approx 10$.
    \item Clustering: $\mathcal{O}(M^2 + K_{\max} M^2)$ for pairwise distance computation and sweeping $K \in [2, K_{\max}]$.
    \item Coreset extraction: $\mathcal{O}(M |\mathcal{Z}|)$ for centroid distance computation.
\end{itemize}
All steps are dominated by matrix operations on modest-sized arrays ($M \approx 240$, $|\mathcal{Z}| \approx 10$, $K_{\max} = 12$), costing at most a few seconds per recalibration. This overhead is entirely negligible relative to the dominant cost: heuristic evaluation on instances.

\subsection{Why Not Optimize Ranking Fidelity Directly?}
\label{app:why_not_fidelity}

A natural alternative to the distribution-preserving principle of Section~\ref{app:cluster_aware_principle} is to select the coreset by \emph{directly optimizing} the quantity we ultimately care about: the fidelity of the coreset-induced heuristic ranking to the full-set ranking. Concretely, one could greedily grow $\mathcal{C}$ so as to maximize the rank correlation between the coreset-mean and full-set-mean scores of the \emph{currently observed} heuristics. We deliberately do \emph{not} adopt this objective. This section explains why, and reports an offline ablation that quantifies the failure mode.

\paragraph{The overfitting hazard.}
Selecting instances to maximize ranking fidelity is an empirical risk minimization over the \emph{sample of heuristics available at selection time}---OISA's archive. Such a coreset learns which instances best discriminate \emph{that particular archive}, but this signal is a property of the archive, not of the instance set $\mathcal{I}$. When a future heuristic population differs in distribution---which it does continually, since the archive is generated online and grows as the search explores new regions---the ranking proxy that was tuned to the archive no longer transfers. The result is the classic bias--variance trade-off: near-zero in-sample error but inflated out-of-sample error. This hazard is especially acute for OISA, whose archive is \emph{small and non-stationary in exactly the phase where acceleration matters most}---early in the search, when few heuristics have been evaluated.

\paragraph{Offline ablation protocol.}
To measure this effect without confounding it with the search dynamics, we run a fully offline experiment. We add a \emph{rank-preserving} selector that greedily maximizes the Spearman correlation between the coreset-mean and full-set-mean ranking of the archive heuristics, and compare it against the geometry-based selectors (random, centroid-nearest, and quantile-uniform) that are blind to the ranking objective. For each of four independent archives (three CVRP runs of increasing size and one LLC run), we (i) build each coreset from the archive alone, (ii) measure its \emph{in-sample} fidelity on the archive heuristics that guided selection, and (iii) measure its \emph{out-of-sample} fidelity on a disjoint, held-out population of deep-tuned heuristics (94 for CVRP, 100 for LLC) that the selector never saw. The gap between the two is the generalization error. All coresets use the same retention $\rho=0.3$; the held-out heuristics are never consulted during selection, so the comparison is free of circular reasoning.

\paragraph{Results.}
Table~\ref{tab:why_not_fidelity} reports the outcome. The rank-preserving selector achieves near-perfect \emph{in-sample} fidelity in every case ($\rho_{\mathrm{in}} \ge 0.99$)---it is, after all, optimizing precisely this quantity. Its \emph{out-of-sample} fidelity, however, is entirely governed by how well the archive represents the held-out population, and the generalization gap shrinks monotonically as the archive grows: from $+0.15$ on the smallest archive ($505$ heuristics) to $+0.03$ on the largest ($6{,}474$). On the two small-to-medium archives the rank-preserving coreset is \emph{overtaken by the far simpler centroid selector} on held-out data ($0.848$ and $0.925$ versus $0.944$ and $0.943$), despite its near-perfect in-sample score---a textbook signature of overfitting. Only on the two large archives does directly optimizing fidelity pay off out-of-sample.

\begin{table}[h]
\centering
\small
\setlength{\tabcolsep}{4pt}
\begin{tabular}{llcccc}
\toprule
 &  & \multicolumn{3}{c}{Rank-preserving} & Best geom. \\
\cmidrule(lr){3-5}\cmidrule(lr){6-6}
Task & Archive & $\rho_{\mathrm{in}}$ & $\rho_{\mathrm{out}}$ & Gap & $\rho_{\mathrm{out}}$ \\
\midrule
CVRP & 505   & 0.999 & 0.848 & $+0.151$ & \textbf{0.944} \\
CVRP & 967   & 0.999 & 0.925 & $+0.074$ & \textbf{0.943} \\
CVRP & 6{,}474 & 0.995 & \textbf{0.963} & $+0.032$ & 0.943 \\
LLC  & 6{,}765 & 0.990 & \textbf{0.872} & $+0.118$ & 0.818 \\
\bottomrule

\end{tabular}
\caption{Directly optimizing ranking fidelity overfits the archive. \emph{Rank-pres.}\ greedily maximizes in-sample rank correlation; \emph{best geom.}\ is the strongest geometry-based selector (blind to the ranking objective) on the same archive. $\rho_{\mathrm{in}}$: fidelity on the archive heuristics used for selection; $\rho_{\mathrm{out}}$: fidelity on a disjoint held-out heuristic population; Gap $=\rho_{\mathrm{in}}-\rho_{\mathrm{out}}$. The gap shrinks as the archive grows, and on small/medium archives the rank-preserving coreset loses to the simpler geometric selector out-of-sample (\textbf{bold}: higher $\rho_{\mathrm{out}}$).}
\label{tab:why_not_fidelity}
\end{table}

\paragraph{Implication for OISA.}
This is precisely the regime OISA cannot rely on. Its archive is assembled online and is smallest early in the search---exactly when a fidelity-optimized coreset would overfit most severely, and exactly when a mis-specified coreset would do the most damage by misdirecting the search from the outset. The distribution-preserving principle of Section~\ref{app:cluster_aware_principle} sidesteps this failure mode by being \emph{algorithm-agnostic}: it makes no assumption about which future heuristics will be ranked, and instead guarantees that every behavioral regime of $\mathcal{I}$ remains represented at its natural prevalence. It thus trades a fragile, archive-dependent optimum for a robust guarantee that holds regardless of how the heuristic population evolves. We therefore treat rank-preserving selection as an informative \emph{diagnostic}---an estimate of the achievable fidelity ceiling when the archive is a good proxy for the future---rather than as a deployable selection rule.

\section{Task descriptions and heterogeneous instance set construction}
\label{appendix_tasks}

We evaluate OISA across three representative automated algorithm design tasks spanning routing, packing, and online decision-making problems. Among these, the CVRP and LLC tasks are constructed with explicitly heterogeneous instance distributions to assess OISA's ability to select a representative coreset from a complex instance set, whereas the OBP task follows a single Weibull distribution to examine OISA's effectiveness on a homogeneous instance set.

\subsection{Capacitated Vehicle Routing Problem (CVRP)}
\label{appendix_task_cvrp}

\textbf{Problem definition.} The CVRP generalizes the TSP to a multi-vehicle setting with explicit capacity constraints. Given a depot $v_0$ and a set of customers $\{v_1, \dots, v_n\}$, each customer $v_i$ is associated with a location $\mathbf{x}_i \in [0,1]^2$ and an integer demand $d_i \in \mathbb{Z}^+$, where $d_0 = 0$.
Each vehicle has a fixed capacity $Q \in \mathbb{Z}^+$, and the travel cost between any two locations is defined as the Euclidean distance $c_{ij} = \lVert \mathbf{x}_i - \mathbf{x}_j \rVert_2$.

The objective is to find a set of routes $\mathcal{R} = \{r_1, \dots, r_m\}$ such that each route starts and ends at the depot $v_0$, every customer is served exactly once, and the total demand along each route satisfies the capacity constraint
$\sum_{v_i \in r_k} d_i \le Q$. The goal is to minimize the total travel distance of all routes.

\textbf{Designed algorithm.} LHD aims to design a constructive routing heuristic. The target algorithm incrementally constructs routes by selecting the next customer to serve at each step, conditioned on the current vehicle location, the set of unserved customers, and the remaining vehicle capacity. The performance of the designed algorithms is evaluated using the optimality gap relative to LKH-3.

\textbf{Instance generation protocol.}
To induce diverse logistical scenarios and heterogeneous algorithmic responses, we generate CVRP instances with varying spatial and demand characteristics:
\begin{itemize}[itemsep=3pt, topsep=0pt, parsep=0pt]
    \item \textbf{Uniform.} Customer coordinates are sampled uniformly from $[0,1]^2$, with demands drawn from a uniform distribution $U[1, 9]$. This setting serves as a balanced baseline.
    \item \textbf{Clustered.} Customers are generated around $3$ to $6$ randomly sampled centroids using a Gaussian mixture model with standard deviation $\sigma = 0.06$. This configuration simulates geographically concentrated delivery regions.
    \item \textbf{Heavy Demand.} Customer coordinates are sampled uniformly, while demands are drawn from $U[0.4Q, 0.7Q]$. In this regime, vehicles can typically serve only one or two customers per route, shifting the optimization emphasis from routing efficiency to capacity-aware packing.
\end{itemize}

\textbf{Dataset composition.} By jointly varying the problem scale (number of customers $n$), capacity constraints ($Q$), and instance distributions, we construct $12$ CVRP groups. Each group contains $20$ instances, yielding a total of $240$ instances.
The detailed specifications of all groups are summarized in Table~\ref{tab:cvrp_dataset}.

\begin{table}[h]
\centering
\caption{Specification of the heterogeneous CVRP datasets. The benchmark covers varying node scales and capacity constraints.}
\label{tab:cvrp_dataset}
\begin{tabular}{@{}clcccc@{}}
\toprule
\textbf{Group ID} & \textbf{Config} & \textbf{Distribution} & \textbf{Size ($n$)} & \textbf{Cap ($Q$)} & \textbf{Instance IDs} \\ \midrule
1 & \multirow{3}{*}{Baseline} & Clustered & $30$--$60$ & $30$--$60$ & $[0,20)$ \\
2 & & Heavy & $30$--$60$ & $30$--$60$ & $[80,100)$  \\
3 & & Uniform & $30$--$60$ & $30$--$60$ & $[160,180)$  \\ \midrule

4 & \multirow{3}{*}{Scale Up} & Clustered & $80$--$120$ & $30$--$60$ & $[20,40)$  \\
5 & & Heavy & $80$--$120$ & $30$--$60$ & $[100,120)$  \\
6 & & Uniform & $80$--$120$ & $30$--$60$ & $[180,200)$  \\ \midrule

7 & \multirow{3}{*}{Large} & Clustered & $180$--$200$ & $30$--$60$ & $[40,60)$ \\
8 & & Heavy & $180$--$200$ & $30$--$60$ & $[120,140)$  \\
9 & & Uniform & $180$--$200$ & $30$--$60$ & $[200,220)$  \\ \midrule

10 & \multirow{3}{*}{High Cap} & Clustered & $80$--$120$ & $90$--$110$ & $[60,80)$  \\
11 & & Heavy & $80$--$120$ & $90$--$110$ & $[140,160)$  \\
12 & & Uniform & $80$--$120$ & $90$--$110$ & $[220,240)$  \\ \bottomrule
\end{tabular}
\end{table}

\subsection{Online Bin Packing (OBP)}
\label{appendix_task_obp}

\textbf{Problem definition.} 
The Online Bin Packing (OBP) problem considers packing a sequence of items into a minimum number of bins, each with a fixed capacity $C \in \mathbb{R}^+$. 
Items arrive sequentially and must be irrevocably assigned to bins upon arrival, without knowledge of future items.

Formally, let $I = (i_1, i_2, \dots, i_n)$ denote a sequence of $n$ items, where each item $i_j$ has a size $s_j \in (0, C]$. 
A bin is a container with capacity $C$, and a packing is feasible if, for every bin $B_k$,
\begin{equation}
    \sum_{i_j \in B_k} s_j \leq C.
\end{equation}
The objective is to minimize the total number of bins used:
\begin{equation}
    K = |\{B_1, B_2, \dots, B_K\}|.
\end{equation}

In the online setting, the following constraints apply: 
(i) items arrive one-by-one in an unknown order; 
(ii) each item must be assigned immediately upon arrival; and 
(iii) previously packed items cannot be moved or reassigned.

\textbf{Designed algorithm.} LHD aims to design online packing heuristics that compute a priority score over currently open bins for each incoming item, conditioned on the item size and the residual capacities of existing bins. The item is then assigned to the highest-priority bin, or to a new bin if no feasible bin exists. Algorithm performance is evaluated by the excess ratio over the theoretical lower bound on the minimum number of bins required~\cite{martello1990lower}.

\begin{figure}[h]
  \begin{center}
    \centerline{\includegraphics[width=0.5\textwidth]{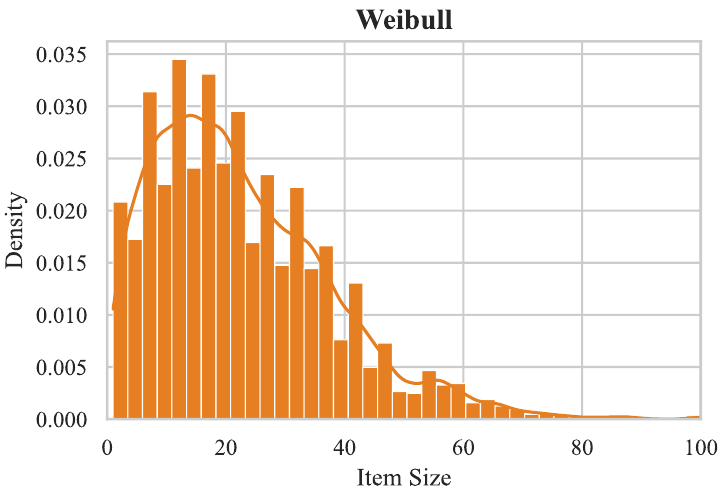}}
    \caption{Illustration of the \textbf{Weibull} item size distribution used in the OBP task. Its long-tailed profile, in which small items dominate but large items occasionally appear, induces characteristic online packing behaviors and decision trade-offs.}
    \label{fig:obp_distribution}
  \end{center}
  \vskip -0.2in
\end{figure}

\textbf{Instance generation protocol.}
In contrast to the heterogeneous CVRP and LLC tasks, we deliberately keep the OBP task homogeneous to examine OISA on a simple instance set. All OBP instances are generated from a single item size distribution with a fixed bin capacity $C = 100$:
\begin{itemize}[itemsep=3pt, topsep=0pt, parsep=0pt]
    \item \textbf{Weibull.} Item sizes follow a Weibull distribution with shape parameter $k = 1.5$ and scale $\lambda = 0.25C$. This setting mimics long-tailed real-world data, where small items dominate but large items occasionally appear.
\end{itemize}

Figure~\ref{fig:obp_distribution} visualizes this item size distribution.

\textbf{Dataset composition.}
The OBP benchmark consists of $4$ groups covering four distinct sequence length regimes, ranging from short to very long horizons. 
Each group contains $20$ instances, yielding a total of $80$ instances.
Detailed specifications of all groups are summarized in Table~\ref{tab:obp_dataset}.

\begin{table}[h]
\centering
\caption{Specification of the OBP groups. All instances follow a single Weibull item size distribution, and the benchmark evaluates performance across varying stream lengths.}
\label{tab:obp_dataset}
\begin{tabular}{@{}clccc@{}}
\toprule
\textbf{Group ID} & \textbf{Horizon} & \textbf{Distribution} & \textbf{Length ($n$)} & \textbf{Instance IDs} \\ \midrule
1 & Short     & Weibull & $200$--$500$   & $[0, 20)$  \\
2 & Medium    & Weibull & $800$--$1000$  & $[20, 40)$ \\
3 & Long      & Weibull & $1200$--$1500$ & $[40, 60)$ \\
4 & Very Long & Weibull & $1700$--$2000$ & $[60, 80)$ \\ \bottomrule
\end{tabular}%
\end{table}

\subsection{Lunar Lander Control (LLC)}
\label{appendix_task_llc}

\textbf{Problem definition.} 
The Lunar Lander Control (LLC) task considers a control problem in which an agent must safely land a spacecraft on a designated landing pad under gravity, using limited thrust actions. The environment is adapted from the standard LunarLander benchmark~\cite{gadgil2020solving}. At each time step $t$, the lander is described by a continuous state vector $\mathbf{s}_t = (x_t, y_t, \dot{x}_t, \dot{y}_t, \theta_t, \dot{\theta}_t)$, which represents the lander’s position, velocity, orientation, and angular velocity. The agent selects control actions corresponding to the main engine thrust and side engine torques, which jointly influence the lander’s translational and rotational dynamics. The objective is to control the lander to a smooth touchdown on the landing pad, minimizing fuel consumption while avoiding crashes or excessive impact velocity.

\textbf{Designed algorithm.} 
LHD aims to design reactive control policies that map the current state $\mathbf{s}_t$ to continuous control actions.
Rather than learning a neural policy end-to-end, LHD searches over programmatic policy representations that compute thrust commands based on interpretable, state-dependent rules. The quality of a candidate controller is evaluated by executing it from a given initial state and measuring the cumulative landing reward, which penalizes crashes, hard landings, and excessive fuel usage while rewarding stable and centered touchdowns. A landing episode with cumulative reward exceeding $200$ is regarded as a safe, efficient, and successful landing~\cite{hu2025mles}.

\begin{figure}[h!]
  \begin{center}
    \centerline{\includegraphics[width=0.8\textwidth]{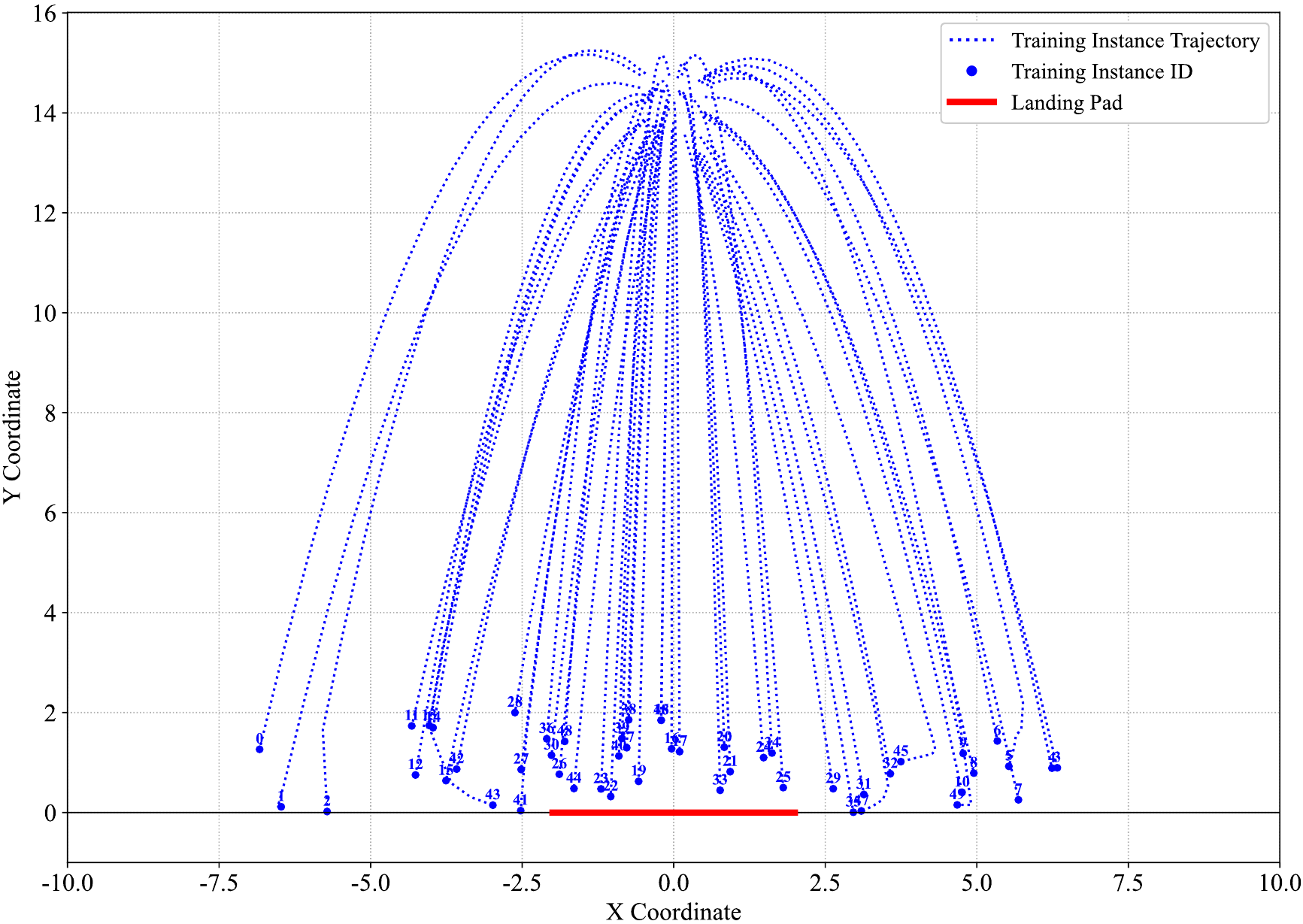}}
    \caption{Uncontrolled descent trajectories of the $50$ instances in the LLC task. Different initial states lead to distinct descent patterns, reflecting varying levels of control difficulty and necessitating control policies with different degrees of aggressiveness.}
    \label{fig:LLC_training}
  \end{center}
  \vskip -0.2in
\end{figure}

\textbf{Dataset composition.}
To explicitly introduce heterogeneity in control difficulty, we construct LLC instances by varying the lander's initial state. The instance set contains $50$ instances covering a wide range of initial velocities and orientations.
These initial conditions induce qualitatively different uncontrolled descent trajectories, as illustrated in Figure~\ref{fig:LLC_training}. Some instances require highly aggressive and early thrust corrections to prevent divergence, while others admit smoother and more fuel-efficient control strategies.

\section{Methodology Details of EoH-PO}
\label{app:eohpo}

EoH-PO extends EoH by coupling structural search with in-the-loop parameter optimization. Crucially, \emph{EoH's search operators, parent selection, and survival logic remain entirely unchanged}; the modifications are (i) enriched prompts that instruct the LLM to produce algorithms accompanied by explicitly declared tunable parameters, (ii) a parameter-optimization operator that produces multiple parameter-optimized variants of a given structure, and (iii) a lineage-based individual organization that tracks these variants without disrupting EoH's population dynamics.

\subsection{LLM-Declared Parameter Space}
\label{app:eohpo_space}

A prerequisite for in-the-loop tuning is knowing \emph{what} to tune. EoH-PO delegates this to the LLM: each operator prompt preserves EoH's original intent verbatim but appends a structured JSON output contract requiring the model to return its natural-language \texttt{thought}, the function \texttt{code}, and a list of declared tunable parameters \texttt{params}. Each parameter specifies a \texttt{name}, \texttt{type} (\texttt{float}, \texttt{int}, or \texttt{categorical}), search range \texttt{[low, high]} (or a discrete option set \texttt{options} for categoricals), \texttt{default} value, and an optional \texttt{log\_scale} flag for quantities spanning orders of magnitude. 

Responses that fail JSON parsing fall back to free-text extraction, yielding a runnable function with no declared knobs---graceful degradation to plain EoH.

\subsection{Parameter Optimization as a Multi-Output Operator}
\label{app:eohpo_operator}

To minimize disruption to EoH's proven search logic, EoH-PO implements parameter optimization as an \emph{additional operator} (P1) invoked alongside EoH's native crossover and mutation operators (E1, E2, M1, M2). The key distinction is cardinality: while each crossover or mutation call produces \emph{one} offspring, a single P1 invocation produces $B$ individuals---a trajectory of parameter-tuned variants explored by the inner optimization loop.

\paragraph{When to tune.}
The P1 operator participates in the same round-robin schedule as EoH's native operators, invoked when selected by the operator pool. When triggered, it applies to the \emph{best-scoring individual in the population that has declared numeric parameters and has not yet been tuned}. This once-per-structure policy ensures diversity: every promising structure gets one tuning opportunity, but computational budget is not wasted re-tuning the same skeleton.

\paragraph{How to tune.}
The operator normalizes the structure's declared numeric parameters to $[0,1]$ (applying log-transform for those flagged \texttt{log\_scale}), initializes CMA-ES at the LLM's declared defaults, and runs up to $B$ evaluations (with early stopping on convergence). Each CMA-ES proposal is decoded back to concrete parameter values, substituted into the function body, evaluated on the task, and returned to CMA-ES as fitness feedback. This inner loop runs independently of the LLM; all $B$ variants share the parent's algorithmic structure and inherit its \texttt{lineage\_id}, creating a parameter-space family.

\paragraph{Lineage-based individual management.}
Unlike EoH's operators, which produce one offspring that either enters the population or is discarded, the P1 operator floods the evaluator with $B$ variants of the same structure. To prevent any single algorithmic structure from overwhelming the population, EoH-PO enforces a \emph{one-best-per-lineage} invariant in its population container: when a new variant of an existing lineage is evaluated, it \emph{replaces} the previous lineage representative if superior, or is discarded otherwise. Variants from different lineages (different structure skeletons or different LLM-generated origins) coexist and compete freely. This design preserves EoH's intended selection pressure---favoring \emph{structural} diversity---while allowing each structure to present its best-tuned self.

Algorithm~\ref{alg:eohpo} formalizes the workflow, highlighting where EoH-PO diverges from base EoH.

\begin{algorithm}[h]
\caption{EoH-PO: Extending EoH with Deep Parameter Tuning}
\label{alg:eohpo}
\begin{algorithmic}[1]
\REQUIRE Task $\mathcal{T}$, LLM budget $B_{\mathrm{LLM}}$, operator pool $\{\text{E1, E2, M1, M2, P1}\}$, deep budget $B_{\mathrm{deep}}$
\ENSURE Population $\mathcal{P}$
\STATE Initialize $\mathcal{P} \gets \emptyset$ (lineage-aware container), $\mathcal{S}_{\mathrm{tuned}} \gets \emptyset$, $n_{\mathrm{LLM}} \gets 0$
\WHILE{$n_{\mathrm{LLM}} < B_{\mathrm{LLM}}$}
    \STATE Select operator $\mathcal{O}$ from pool (round-robin or weighted sampling)
    \IF{$\mathcal{O} \in \{\text{E1, E2, M1, M2}\}$}
        \STATE \COMMENT{\textbf{EoH's structural operators}}
        \STATE Select parent(s) from $\mathcal{P}$ per $\mathcal{O}$'s rule
        \STATE Prompt LLM with JSON contract; parse function $h$ and declared parameters
        \STATE $n_{\mathrm{LLM}} \gets n_{\mathrm{LLM}} + 1$
        \STATE Tag $h$ with \texttt{lineage\_id} $\gets$ UUID(), \texttt{structure\_id} $\gets$ hash(placeholder body)
        \STATE Evaluate $h$ on $\mathcal{T}$ $\to$ insert into $\mathcal{P}$ (replaces weaker same-lineage if any)
    \ELSE
        \STATE \COMMENT{\textbf{Parameter-tuning operator (P1)}}
        \STATE $h_* \gets \arg\max \{\text{score}(h) : h \in \mathcal{P},\ h \text{ has numeric params},\ h.\text{structure\_id} \notin \mathcal{S}_{\mathrm{tuned}}\}$
        \IF{$h_*$ exists}
            \STATE Normalize $h_*$'s numeric parameters to $[0,1]$ (log-transform where flagged)
            \STATE Initialize CMA-ES at $h_*$'s defaults with budget $B_{\mathrm{deep}}$
            \WHILE{CMA-ES budget remains \AND not converged}
                \STATE Sample batch $\{x_1, \dots, x_k\}$ from CMA-ES in normalized space
                \FOR{each $x_i$}
                    \STATE Decode $x_i$ $\to$ substitute into $h_*$ $\to$ variant $v_i$
                    \STATE $v_i.\text{lineage\_id} \gets h_*.\text{lineage\_id}$, $v_i.\text{structure\_id} \gets h_*.\text{structure\_id}$
                    \STATE Evaluate $v_i$ on $\mathcal{T}$ $\to$ insert into $\mathcal{P}$
                \ENDFOR
                \STATE Update CMA-ES with evaluations
            \ENDWHILE
            \STATE $\mathcal{S}_{\mathrm{tuned}} \gets \mathcal{S}_{\mathrm{tuned}} \cup \{h_*.\text{structure\_id}\}$
        \ENDIF
    \ENDIF
\ENDWHILE
\RETURN $\mathcal{P}$
\end{algorithmic}
\end{algorithm}

\end{document}